\pdfoutput=1
\documentclass[letterpaper]{article}
\usepackage{aaai2027} 
\usepackage[hyphens]{url}
\usepackage{graphicx}
\usepackage{natbib}
\usepackage{caption}
\usepackage{amsmath, amssymb, amsthm, bm}
\usepackage{booktabs, multirow}
\usepackage{colortbl}
\usepackage{array}
\newtheorem{proposition}{Proposition}
\newcommand{\method}{SCALE}
\newcommand{\Sim}[1]{\ensuremath{\mathrm{Sim}(#1)}}
\usepackage[export]{adjustbox}
\usepackage{mathtools}
\usepackage{enumitem}

\usepackage{tabularx}
\newcolumntype{C}{>{\centering\arraybackslash}X}
\definecolor{oursgreen}{RGB}{232,244,232}
\definecolor{tablegray}{RGB}{245,245,245}

\title{\method: Correcting Scale Drift with Contamination-Agnostic Loop Closure \\ in Geometric Foundation-Model SLAM}
\author{
    Chungjae Choe\textsuperscript{\rm 1,2},
    Jungho Lee\textsuperscript{\rm 3},
    Seokjun Lee\textsuperscript{\rm 2},
    NakMyoung Sung\textsuperscript{\rm 2},
    Changick Kim\textsuperscript{\rm 1}\thanks{Corresponding author: Changick Kim (changick@kaist.ac.kr)}
}
\affiliations{
    \textsuperscript{\rm 1}School of Electrical Engineering, KAIST\\
    \textsuperscript{\rm 2}AX Research Division, Korea Electronics Technology Institute (KETI)\\
    \textsuperscript{\rm 3}NAVER AI Lab\\
    \{cjchoe1, sjlee88, nmsung\}@keti.re.kr, jungho.lee\_v@navercorp.com, changick@kaist.ac.kr
}
\begin{document}
\maketitle

\begin{abstract}
We address scale drift, a principal trajectory error in simultaneous localization and mapping (SLAM) systems built on a geometric foundation model (GFM). Such systems reconstruct a video in a fixed number of frames (a \emph{chunk}) and align consecutive chunks with a similarity ($\mathrm{Sim}(3)$) transform. Loop closure could repair this drift, but existing systems reject any loop they cannot trust, which is most fragile in large repetitive environments where false loops proliferate. Yet we identify a \emph{scale--pose asymmetry}: a false loop misplaces the pose by up to the environment size but affects scale only slightly, since look-alike places share a similar physical size. We propose \textbf{\method{}} (SLAM with Contamination-Agnostic Loop Edges), a training-free approach that exploits this asymmetry. Rather than filtering false loops, \method{} first corrects scale drift in closed form over every loop candidate, with bounded contamination bias. A pose graph then corrects pose, using only the loop candidates that agree with the corrected scale. Across seven benchmarks spanning indoor rooms to multi-kilometer driving, \method{} achieves state-of-the-art accuracy and is the only system to complete all 77 sequences.
\end{abstract}

\begin{links}
    \link{Project page}{https://cjchoe-kr.github.io/SCALE}
\end{links}

\section{Introduction}
\label{sec:intro}

Feed-forward geometric foundation models (GFMs) \citep{wang2025vggt,pi3,wang2026vggtomega} reconstruct accurate geometry from sequential RGB images. Recently, GFM-based simultaneous localization and mapping (SLAM) systems have extended them to long unbounded video: they reconstruct a fixed number of frames (a \emph{chunk}) in a single inference, then align consecutive chunks with a similarity transform (\Sim{3}) \citep{vggtlong,swiftvggt}. However, an RGB-only approach cannot recover the absolute size of an environment \citep{hartley2004multiple}, so each chunk is reconstructed at a different scale. Due to this scale ambiguity, chunk alignment cannot be perfect, and the alignment error accumulates into trajectory drift. The standard remedy is loop closure \citep{strasdat2010scale}, which retrieves overlapping observations in a scene and uses their relative transform to correct the drift accumulated across the intervening chunks.

Recent GFM-based SLAM handles trajectory drift in two orthogonal ways: conventional loop closure and learned drift suppression. VGGT-Long and SwiftVGGT \citep{vggtlong,swiftvggt} exploit the first: they discard low-similarity loop candidates by thresholding, then let a robust pose-graph optimization \citep{sunderhauf2012vertigo,latif2013rrr,lee2013em} down-weight the remaining outliers. On the other hand, LoGeR \citep{loger} is a learning-based approach, showing innovation with a long-context model that replaces loop closure entirely. Although effective, it requires large-horizon training data and a curriculum on high-end GPUs, which could limit its usability. Loop closure needs no such training and applies to any frozen backbone, yet two decades of robust SLAM have focused on discarding a false loop while assuming it only harms the trajectory estimate.

\begin{figure}[t]
\centering
\includegraphics[width=\columnwidth,valign=c]{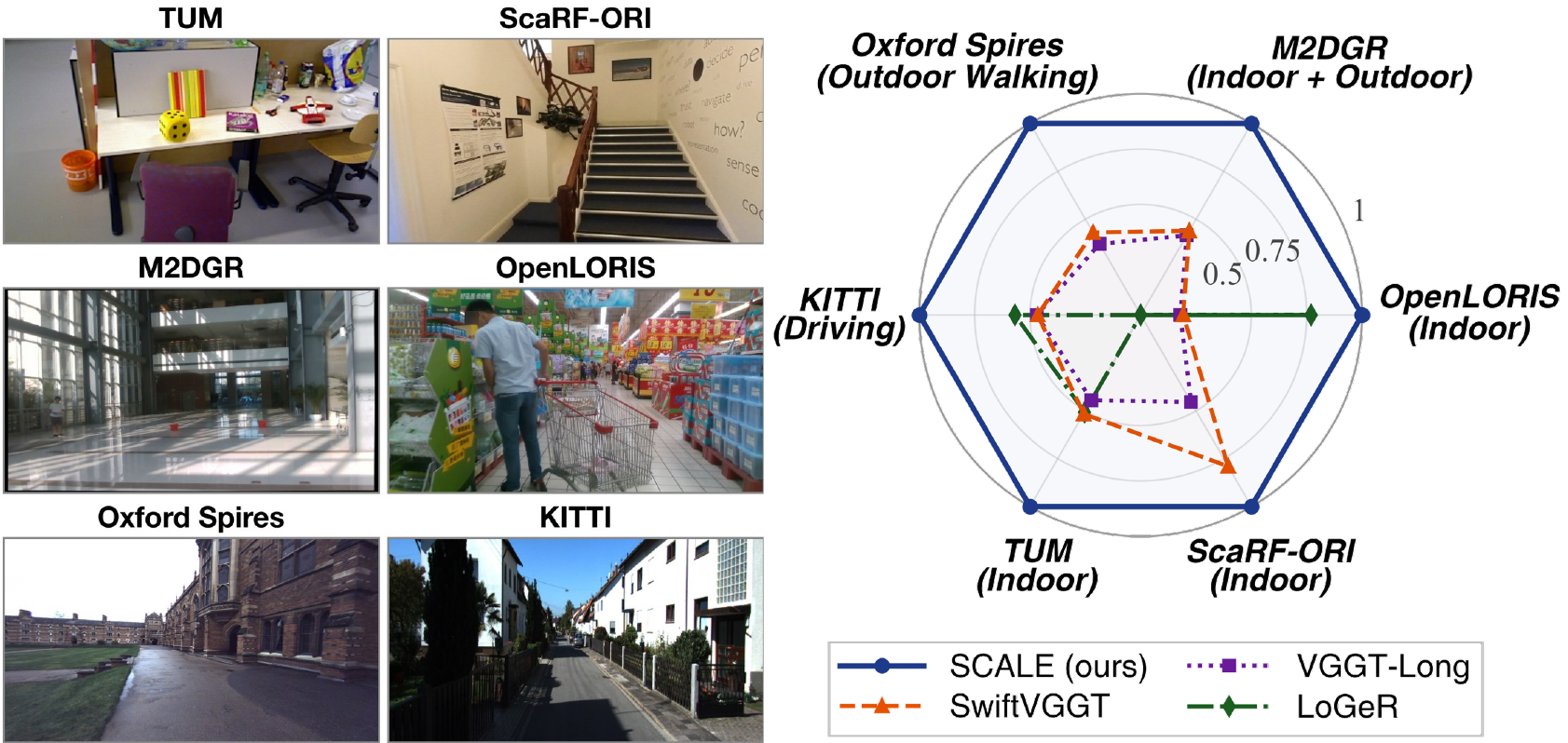}
\caption{\method{} operates across various benchmark domains, from room-scale indoor to multi-kilometer outdoor (left). Relative accuracy (ATE) per domain, where 1 is the best method on each sequence and collapse to the center marks failures under the same hardware budget (right).}
\label{fig:teaser}
\end{figure}

\textbf{In GFM-based SLAM, a false loop is not an outlier to reject but a measurement to exploit.} Consider two corridors at opposite ends of a building that look nearly identical. A false loop treats them as one place, so its pose measurement is wrong by their separation, up to the size of the environment. However, its scale measurement stays relatively accurate: the two corridors span a similar physical size. We call this the \emph{scale--pose asymmetry}, and Table~\ref{tab:asymmetry} summarizes the treatment it dictates. Thus, scale is both robust to loop contamination and the dominant component of the trajectory drift to correct.

Such asymmetry follows from two facts about the chunk-based GFM structure: (1) scale ambiguity propagates through the chunk alignment chain, and (2) a false loop still measures scale reliably. For (1), the chunk-wise \Sim{3} alignment between differently scaled chunks is the primary source of trajectory drift, while each single chunk has one consistent scale from a single GFM inference. Classical monocular SLAM spreads this scale error across thousands of coupled poses and landmarks in bundle adjustment. By contrast, in GFM-based SLAM, this reduces to a single unknown scale per chunk, so simple scale correction removes much of the trajectory drift. For (2), two look-alike scenes share a similar physical size. Monocular GFMs have no absolute reference, so they set each chunk's scale from appearance. Thus, the two chunks receive a consistent scale, and even a false loop between them stays reliable in scale though wrong in pose.

\begin{table}[t]
\centering
\small
\setlength{\tabcolsep}{4pt}
\begin{tabular*}{\columnwidth}{@{\extracolsep{\fill}}lll@{}}
\toprule
Measurement & False-loop error & Treatment \\
\midrule
Scale (1 DOF) & scene-scale variation  & use \textbf{all} candidates \\
Pose (6 DOF)  & up to environment size & filter, then check \\
\bottomrule
\end{tabular*}
\caption{The scale--pose asymmetry: a false loop corrupts the two loop measurements very differently, and \method{} treats each accordingly.}
\label{tab:asymmetry}
\end{table}
 
We present \textbf{\method{}} (SLAM with Contamination-Agnostic Loop Edges), a training-free method that corrects scale drift from contaminated loop candidates (i.e., both genuine and false). The proposed method has two back-end stages following the \emph{scale--pose asymmetry}. 1) The \emph{scale stage} feeds every loop candidate into a 1-DOF linear least-squares problem in log form that has a closed-form solution. This stage yields the scale-corrected trajectory, ground-truth-free reference for the next stage. 2) The \emph{pose stage} admits into a Sim(3) pose graph only the candidates consistent with that reference, and discards the pose-graph optimization result whenever it drifts too far from the scale-corrected trajectory. For loop candidate retrieval, we design a lightweight training-free 128-dimensional descriptor built from the geometric and appearance features of the GFM; it aims to rank candidates by similarity rather than filtering them. In summary, our contributions are:
\begin{itemize}
\item We identify the \emph{scale--pose asymmetry} in chunk-based GFM SLAM: a false loop is wrong about \emph{where} but nearly right about \emph{how big}. We characterize when this bounded scale error lets a least-squares estimate over all loop candidates recover scale. This bound is not assumed: we measure the scale error of false loops across indoor and outdoor benchmarks.
\item We propose \method{}, a training-free back-end that exploits the \emph{scale--pose asymmetry} in two stages: a closed-form scale correction over every loop candidate, and a gated Sim(3) pose optimization with a ground-truth-free fallback. It transfers across three GFM backbones without retraining.
\item Across seven benchmarks (77 sequences), \method{} achieves the lowest mean error on six and is the only system to complete every sequence, including an 18{,}265-frame one on which every compared baseline fails.
\end{itemize}

\section{Related Work}
\label{sec:related}

\noindent\textbf{Robust Loop Closure.}
The robust back-end refines a single premise: false loops corrupt the solution, so reject them. Switchable constraints~\citep{sunderhauf2012vertigo}, dynamic covariance scaling~\citep{agarwal2013dcs}, expectation-maximization over outlier assignments~\citep{lee2013em}, consistency-based selection~\citep{latif2013rrr,mangelson2018pcm}, and graduated non-convexity~\citep{yang2020gnc} differ in how they reject, never in whether. 

\noindent\textbf{Geometric Foundation Model SLAM.}
GFMs \citep{wang2025vggt,pi3, wang2026vggtomega} are extended to unbounded video by chunking and alignment (VGGT-Long \citep{vggtlong}, SwiftVGGT \citep{swiftvggt}), submap graphs \citep{maggio2025vggtslam,maggio2026vggtslam2}, tracking against a foundation prior \citep{murai2025mast3rslam}, or test-time optimization \citep{loger}. All close loops in the classical way, place recognition followed by verification, and none exploits the asymmetry we measure. LASER~\citep{ding2026laser} and TALO~\citep{zhang2026talo} refine the alignment between adjacent windows and are orthogonal to our loop-based correction.

\noindent\textbf{Monocular Scale Drift.}
The classical correction is 7-DOF pose-graph optimization over verified loops \citep{strasdat2010scale}; later systems add semantic priors \citep{smoreslam}, learned correctors \citep{sceslam}, or classical-SLAM anchoring \citep{scarfslam}, all assuming verified constraints or extra supervision. Our claim concerns the GFM form of the problem: drift concentrates into one scalar per chunk and can be closed without verified loops. Systems that keep a single global scale (DROID-SLAM \citep{teed2021droid}, FoundationSLAM \citep{foundationslam}) are not chunk-based.

\section{The Scale--Pose Asymmetry}
\label{sec:asymmetry}

This section identifies the \emph{scale--pose asymmetry}: the pose and scale in a loop closure deserve different treatments.

\subsection{Preliminaries: Chunk-based GFM SLAM}
\label{sec:setup}

We follow the chunk-based GFM SLAM pipeline of prior
works~\citep{vggtlong,swiftvggt}. A frozen GFM maps chunk $k$ of an RGB stream (e.g., 60
frames) to a point map and camera poses in its own local frame; like any monocular
reconstruction, this local frame has an unknown overall scale. Consecutive chunks are then
\emph{chained} (chunk alignment): from the frames that chunks $k$ and $k{+}1$ share (e.g., 30 overlapping
frames), the pipeline estimates a similarity transform $T_k = (s_k, R_k, t_k) \in
\mathrm{Sim}(3)$ mapping chunk $k{+}1$ into chunk $k$'s frame. We call $T_k$ the
\emph{chunk-to-chunk link} $k$, and the chunks joined by these links the \emph{chunk chain}.
Accumulating the links places every chunk in the first chunk's frame: chunk $j$'s accumulated
transform is

\begin{equation}
\label{eq:chain}
T_{1:j} \;=\; T_1 \cdot T_2 \cdots T_{j-1},
\qquad
s_{1:j} \;=\; \textstyle\prod_{k=1}^{j-1} s_k ,
\end{equation}

\noindent where $s_{1:j}$ is the scale part of the product. Scale is the component that multiplicatively compounds, so we work with $\log s_k$, turning the product into a sum.

Loop closure adds constraints between distant chunks. A retrieval model proposes a loop candidate pair $(i,j)$ of chunks. The GFM then reconstructs a batch mixing
frames from both chunks, and aligning this reconstruction against chunk $i$ and chunk $j$ gives their relative transform, including the relative scale $\hat{s}_{ij}$~\citep{vggtlong}. We call this step \emph{joint re-inference} and its output $\hat{s}_{ij}$ the \emph{loop measurement} of the relative scale; throughout, a hat denotes a quantity from joint re-inference, unlike a chain quantity such as $s_k$. Previous methods filter loop candidates before optimization~\citep{vggtlong,swiftvggt}; we use every loop candidate.

Each link $T_k$ is estimated from the frame overlap between two differently scaled chunks, with no absolute reference to fix the true scale of that link. Thus, link-scale errors compound along the chain (Eq.~\ref{eq:chain}): with $30$-frame stride a $4{,}500$-frame sequence has $150$ links, so even a $1\%$ error per link leaves the scale $1.01^{150}=4.4\times$ off, and the trajectory drifts.

\subsection{False Loops Corrupt Pose, Not Scale}
\label{sec:decomposition}
This section presents a tractable form of the scale drift, then measures the \emph{scale--pose asymmetry} on real datasets.

To correct the scale drift, we first estimate the scale error of each link. Scale compounds multiplicatively, so we use logarithms and the product becomes a sum. Let $s_k^{\star}$ denote the true scale of link $k$ and define its \emph{link-scale error}:
\begin{equation}
\label{eq:dk}
d_k \;=\; \log s_k^{\star} - \log s_k ,
\end{equation}
so that $\log s_k + d_k$ is the true scale of link $k$ in log form. We cannot observe $d_k$ directly. Instead, the chunk chain predicts the relative scale between chunk $i$ and chunk $j$ by accumulating the links in between, $\sum_{k=i}^{j-1} \log s_k$.

Joint re-inference measures the relative scale between chunk $i$ and $j$ directly: $\log \hat{s}_{ij} = \sum_{k=i}^{j-1} \log s_k^{\star} + \delta_{ij}$, where $\delta_{ij}$ is the \emph{loop-scale error}. The gap between the chain prediction and the loop measurement is the \emph{scale misclosure}:

\begin{equation}
\label{eq:misclosure}
m_{ij}
= \underbrace{\log \hat{s}_{ij}}_{\mathclap{\text{\scriptsize loop measurement}}}
\;-\; \underbrace{\textstyle\sum_{k=i}^{j-1} \log s_k}_{\mathclap{\text{\scriptsize chain prediction}}}
\;=\; \underbrace{\delta_{ij}}_{\mathclap{\text{\scriptsize loop error}}}
\;+\; \underbrace{\textstyle\sum_{k=i}^{j-1} d_k}_{\mathclap{\text{\scriptsize accumulated drift}}} ,
\end{equation}
\noindent where the second equality follows from Eq.~\ref{eq:dk} and splits the misclosure $m_{ij}$ into the loop-scale error $\delta_{ij}$ and the accumulated link-scale errors $\sum_k d_k$.

A false loop candidate is wrong about \emph{where} but nearly right about \emph{how big}. A false loop candidate joins two places that appear similar but are not the same place. The pose error is therefore the distance between those two places, which can be as large as the size of the environment. On the other hand, the loop-scale error $\delta_{ij}$ stays small, and the reason lies in how a GFM works. A monocular GFM has no absolute reference and assigns a scale to each chunk from appearance, and loop retrieval proposes a false loop candidate only when the two chunks appear similar. The two chunks therefore receive similar scales, and $\delta_{ij}$ stays on the order of how much scene scale varies inside one environment.

\begin{figure}[t]
\centering
\includegraphics[width=\columnwidth]{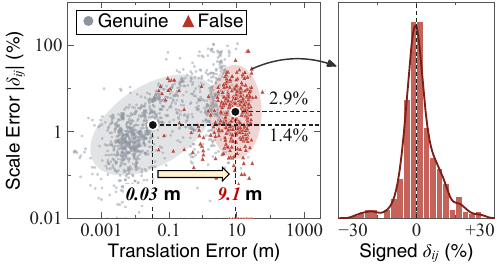}
\caption{False loops corrupt pose, not scale. Each point is a loop candidate from the large indoor scenes of OpenLORIS ($1{,}581$ candidates over 21 sequences); crosses mark the medians, both axes log scaled. From genuine to false candidates the translation error grows from $0.03$ to $9.1$\,m, the scale error only from $1.4$ to $2.9\%$. Right histogram: false-loop scale error is symmetric about zero.}
\label{fig:asymmetry}
\end{figure}

\begin{table}[t]
\centering
\small
\setlength{\tabcolsep}{4pt}
\begin{tabular*}{\columnwidth}{@{\extracolsep{\fill}}lccc@{}}
\toprule
\multirow{2}{*}{False-loop error} & OpenLORIS & Spires & KITTI \\
 & \textit{corridor1-1} & \textit{chch\_02} & \textit{kitti\_08} \\
\midrule
\rowcolor{tablegray}
\multicolumn{4}{@{}l@{}}{\textit{Scale (1 DOF)}} \\
Median $|\delta_{ij}|$ (\%) & 2.9 & 2.1 & 6.3 \\
Signed mean $\delta_{ij}$ (\%) & $+1.7$ & $-1.6$ & $+0.1$ \\
\rowcolor{tablegray}
\multicolumn{4}{@{}l@{}}{\textit{Pose (6 DOF)}} \\
Translation (m) & 45.7 & 41.4 & 289.3 \\
Rotation ($^\circ$) & 94.0 & 46.7 & 6.3 \\
\bottomrule
\end{tabular*}
\caption{False-loop error by component (candidates over 30\,m apart), on the sequence with the most such candidates per domain: indoor robot, outdoor walking, and driving, respectively. Scale is $\delta_{ij}$ in log scale, shown as a percentage.}
\label{tab:false}
\end{table}

Figure~\ref{fig:asymmetry} measures both the pose and scale error on the large indoor scenes of OpenLORIS~\citep{shi2019openlorisscene}. From genuine to false loop candidates, the median translation error grows from $0.03$ to $9.1$\,m, while the median scale error moves only from $1.4$ to $2.9\%$. Table~\ref{tab:false} repeats the measurement on one sequence per domain, restricted to candidates over $30$\,m apart. The translation error grows with the environment, from $45.7$\,m indoors to $289.3$\,m on driving, and the rotation error reaches $94^\circ$. In contrast, the scale error stays within a few percent everywhere, between $2.1$ and $6.3\%$. In addition, $\delta_{ij}$ carries both signs: the signed mean is $+1.7$, $-1.6$, and $+0.1\%$ across the three domains, and the distribution centers on zero (Fig.~\ref{fig:asymmetry}, right histogram). Thus, the two errors behave differently: the pose error follows the size of the environment, while the scale error stays small and takes both signs. Appendix~\ref{app:symmetry} confirms the asymmetry on all seven benchmarks.

We exploit the fact that $\delta_{ij}$ takes both signs: positive and negative $\delta_{ij}$ cancel when many loop candidates are combined. A false loop candidate can enlarge $\delta_{ij}$, and nothing else in Eq.~\ref{eq:misclosure} since chunk alignment alone produces the $d_k$.

\begin{figure*}[t]
\centering
\includegraphics[width=\textwidth]{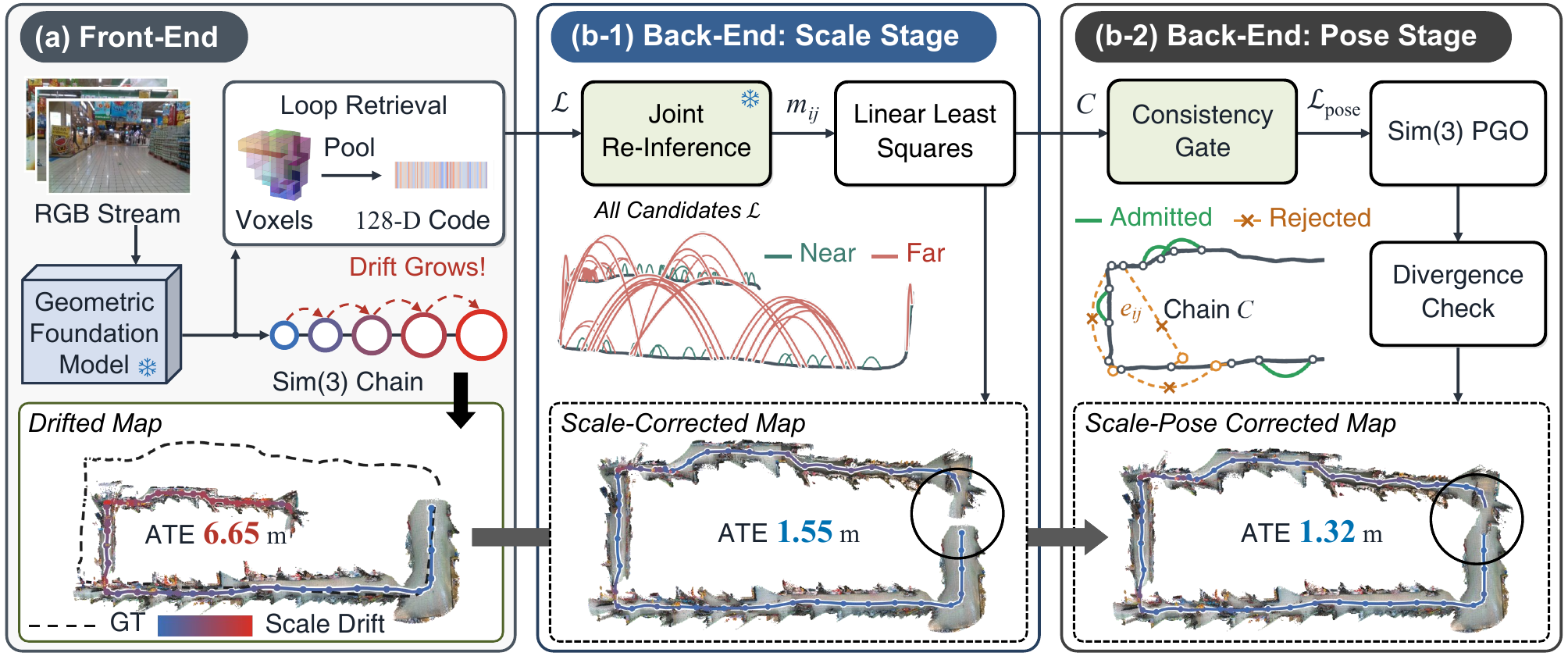}
\caption{The \method{} pipeline. (a) The frozen GFM reconstructs chunks chained by Sim(3)
alignment, and a 128-D voxelized DINO descriptor retrieves loop candidates $\mathcal{L}$. (b-1) The scale stage consumes all candidates (arches), false ones included, through the closed-form solve of
Eq.~\ref{eq:lsq} and restores the corrected chain $C$. (b-2) The pose stage admits the
candidates consistent with $C$ (Eq.~\ref{eq:gate}), optimizes a Sim(3) pose graph
(Eq.~\ref{eq:pgo}), and falls back to $C$ when the divergence check (Eq.~\ref{eq:div}) fails.}
\label{fig:pipeline}
\end{figure*}

\subsection{Closing Scale from Contaminated Candidates}
\label{sec:proposition}

The facts measured in Section~\ref{sec:decomposition} let us include every loop candidate
in the scale estimate whether true or false. Each chunk-to-chunk link $T_k$ has one unknown error $d_k$ in its log scale (Eq.~\ref{eq:dk}). We seek a
\emph{correction} $\sigma_k$ to add to $\log s_k$; the ideal correction is
$\sigma_k = d_k$.
A loop candidate joins chunks $i$ and $j$, and by Eq.~\ref{eq:misclosure} its
misclosure $m_{ij}$ is the total error of the links between those two chunks, plus the loop-scale error $\delta_{ij}$. The corrections on those links must therefore sum to $m_{ij}$:
$\sigma_i + \sigma_{i+1} + \cdots + \sigma_{j-1} \approx m_{ij}$. Every loop candidate gives one such equation. The loop candidates alone leave some links undetermined, so we add a \emph{chain prior}: one equation per link, $\sigma_k \approx 0$, that holds the link at its current scale. Least squares over the \emph{contaminated} candidate set then has a closed-form solution:
\begin{equation}
\label{eq:lsq}
\begin{aligned}
\hat{\bm{\sigma}} \;&=\; \arg\min_{\bm{\sigma}} \underbrace{\sum_{(i,j) \in \mathcal{L}} \Big( {\textstyle\sum_{k=i}^{j-1}} \sigma_k \;-\; m_{ij} \Big)^{2}}_{\mathclap{\text{\scriptsize loop candidates}}} + \underbrace{\lVert \bm{\sigma} \rVert^{2}\vphantom{\sum_{(i,j) \in \mathcal{L}}}}_{\mathclap{\text{\scriptsize chain prior}}} \\
&=\; (A^{\top}\!A + I)^{-1} A^{\top} \mathbf{m},
\end{aligned}
\end{equation}
where $\lVert \bm{\sigma} \rVert^{2} = \sum_k \sigma_k^2$, $\mathbf{m}$ stacks the misclosures $m_{ij}$, and row $(i,j)$ of $A$ is 1 on the links $i \le k < j$ that candidate $(i,j)$ spans and 0 elsewhere. The solution vector $\hat{\bm{\sigma}}$ gives one correction per link and inherits the loop-scale error $\delta_{ij}$ through $\mathbf{m}$; we write $\mathbf{b}$ for the contamination bias this error induces and $V$ for the variance.

\begin{proposition}[Contamination bias of scale-only closure]
\label{prop:bias}
Let $N$ loop candidates enter Eq.~\ref{eq:lsq}, a fraction $\epsilon \in [0,1]$ of
them false. Assume the $\delta_{ij}$ are mean-zero for genuine candidates and
$|\delta_{ij}| \le \Delta$ for false ones, where $\Delta$ is the scene-scale variation
of the environment. Then the contamination bias $\mathbf{b}$ and the variance $V$ satisfy:
\begin{enumerate}[label=(\roman*),leftmargin=2em,topsep=2pt,itemsep=1pt]
\item $\|\mathbf{b}\| \le c \cdot \epsilon \cdot \Delta$ for a constant $c$;
\item $\mathbf{b} = \bm{0}$ if the false $\delta_{ij}$ are symmetric around zero
(equally likely to be $\pm x$);
\item $V$ shrinks as $1/N$ at any $\epsilon$, if the $\delta_{ij}$ are independent
across candidates with bounded variance and the candidates remain evenly spread over the links as $N$ grows.
\end{enumerate}
\emph{(Proof, the constant $c$, and the exact conditions: Appendix~\ref{app:proof}.)}
\end{proposition}

In~(i), the constant $c$ is fixed by $A$ alone, the pattern of how candidates cover the chain; contamination changes only the misclosures $\mathbf{m}$, never $A$, so the bound holds at any contamination level. Section~\ref{sec:decomposition} provides both evidence for the bound $\Delta$ in~(i) (Fig.~\ref{fig:asymmetry}, Table~\ref{tab:false}) and the zero-mean symmetry in~(ii) (Fig.~\ref{fig:asymmetry}, right histogram; Appendix~\ref{app:symmetry}); neither is assumed. Property~(iii) means more candidates sharpen the estimate, so retrieval can favor coverage over precision. The independence it assumes can fail: false candidates matching the same wrong place share a scale offset, which is exactly what~(i) bounds. Pose offers neither the bound nor the symmetry: a false candidate's pose error has no $\Delta$ from the environment and no symmetry to cancel it. \method{} therefore closes scale first, from all loop candidates, and then corrects pose from filtered candidates, as detailed in Section~\ref{sec:method}.

\section{\method: The Proposed Method}
\label{sec:method}

As shown in Fig.~\ref{fig:pipeline}, \method{} adds a two-stage back-end to a chained GFM front end: a scale stage and a guarded pose stage, following the \emph{scale--pose asymmetry} of Section~\ref{sec:asymmetry}.

\subsection{Front-End: Reconstruction and Retrieval}
From the RGB stream, the front-end (Fig.~\ref{fig:pipeline}(a)) builds the chunk chain and
retrieves loop candidates.

\noindent\textbf{Chunk Alignment.}
We inherit the chunk-based front end of prior work~\citep{vggtlong,swiftvggt}. A frozen
GFM reconstructs each chunk; we use Pi3~\citep{pi3} by default, the same backbone as
LoGeR~\citep{loger}. Consecutive chunks are aligned by a robust Huber-reweighted IRLS fit~\citep{nelder1972glm} of their overlap, giving the chunk-to-chunk link transforms $T_k$ of Eq.~\ref{eq:chain}.

\noindent\textbf{Loop-candidate Retrieval: a 128-D voxel descriptor.}
Since the scale stage tolerates contamination (Proposition~\ref{prop:bias}), loop-candidate retrieval requires coverage, not precision. This lets us design a lightweight, training-free descriptor built from the DINO features of the GFM backbone~\citep{pi3}, soft-binned into a $6\times6\times6$ voxel grid using the GFM's point geometry, then projected to 128 dimensions, with no separate place-recognition network. It ranks candidate pairs by cosine similarity and splits them by frame gap $|i-j|$. Pairs within one chunk length ($60$ frames) fall inside a single chunk and carry no loop information, so we skip them. Wider pairs follow the $0.85$ threshold of VGGT-Long~\citep{vggtlong} up to a $300$-frame gap. Beyond that, no threshold works: over a long gap the camera revisits at a different heading, so a genuine loop can score below an aliased false pair. We keep every such pair by rank, with no similarity cut, and let the scale stage absorb the false ones. A SIFT epipolar check~\citep{lowe2004sift} bounds the number of joint re-inferences; it protects compute, not accuracy, and disabling it does not degrade the scale result (Section~\ref{sec:experiments}).

\subsection{Back-End: Contamination-Agnostic Closure}
Our back-end (Fig.~\ref{fig:pipeline}(b)) follows Section~\ref{sec:asymmetry}: scale tolerates contamination and takes every candidate; pose does not, so it is guarded at input and output.

\noindent\textbf{Scale Stage: Closure Over All Candidates.}
For each candidate pair $(i,j)$, joint re-inference yields the relative scale
$\hat{s}_{ij}$ and hence the misclosure $m_{ij}$ (Eq.~\ref{eq:misclosure}). The stage runs
unconditionally on the full candidate set, with uniform weights and no robust kernel
(licensed by Proposition~\ref{prop:bias}), solving Eq.~\ref{eq:lsq} for $\hat{\bm{\sigma}}$
in closed form. It then corrects the scale of each chunk-to-chunk link $T_k=(s_k,R_k,t_k)$,
\begin{equation}
\label{eq:rescale}
s_k \;\leftarrow\; s_k\, e^{\hat{\sigma}_k}, \qquad R_k,\, t_k \text{ unchanged}.
\end{equation}

Since every link now carries its corrected scale, re-accumulating the chain
(Eq.~\ref{eq:chain}) repositions every chunk at $T_{1:j}=T_1\cdots T_{j-1}$ without touching
any $R_k$ or $t_k$; this is the corrected chain $C$.

\noindent\textbf{Pose Stage: Guarded Sim(3) Pose Graph.}
Unlike scale, pose does not average out contamination (Section~\ref{sec:proposition}):
a false loop cannot be absorbed, only excluded. Pose information is still worth using,
so \method{} runs a conventional pose-graph optimization (PGO)~\citep{strasdat2010scale},
but filters candidates at its input with a consistency gate and screens the result at its
output with a divergence check.

\emph{Input: consistency gate.}
For each candidate $(i,j)$, joint re-inference (Section~\ref{sec:setup}) measures a relative
translation $\hat{t}_{ij}$, and the corrected chain $C$ predicts $t^{C}_{ij}$. The gate scores
each candidate by the translation residual $e_{ij} = \lVert \hat{t}_{ij} - t^{C}_{ij} \rVert$
and admits those below $\kappa$ times the median:
\begin{equation}
\label{eq:gate}
\mathcal{L}_{\mathrm{pose}} = \big\{\, (i,j) \in \mathcal{L} : e_{ij} < \kappa\, \mathrm{med}_{\mathcal{L}}(e) \,\big\}, \quad \kappa = 3.
\end{equation}
Half the candidates exceed the median by definition, so $\kappa=1$ would discard half;
$\kappa=3$ removes only those that disagree with $C$ most strongly. The gate is not a
false-loop detector: genuine and false candidates overlap in $e_{ij}$, since a drifted
genuine loop can exceed an aliased false one. What harms the pose graph is a large $e_{ij}$,
not the label.

\emph{Optimization.}
On the admitted set $\mathcal{L}_{\mathrm{pose}}$, \method{} optimizes a full Sim(3) pose
graph over chunk poses $\{P_k\}$, initialized at the corrected chain $C$:
\begin{equation}
\label{eq:pgo}
\resizebox{\columnwidth}{!}{$\displaystyle
\min_{\{P_k\}} \;
\underbrace{\sum_{k} \big\lVert \mathrm{Log}\big( (T^{C}_{k})^{-1} P_k^{-1} P_{k+1} \big) \big\rVert^{2}}_{\text{\scriptsize odometry (corrected chain)}}
\;+\;
\underbrace{\sum_{(i,j) \in \mathcal{L}_{\mathrm{pose}}} \big\lVert \mathrm{Log}\big( \hat{Z}_{ij}^{-1} P_i^{-1} P_j \big) \big\rVert^{2}}_{\text{\scriptsize admitted loops}}
$} .
\end{equation}
where $T^{C}_{k}$ is the corrected chunk-to-chunk link and $\hat{Z}_{ij}$ the loop's measured
relative Sim(3) (scale part $\hat{s}_{ij}$); $\mathrm{Log}$ is the Sim(3) logarithm. The loss
is plain squared error: robustness comes from the input gate and the output check, not from a
kernel inside the graph.

\emph{Output: divergence check.}
The graph optimizes full Sim(3), so it may perturb the corrected scales. The output check
measures how far the pose graph moved the trajectory from $C$. For each chunk it computes the
displacement $\lVert c_k^{\mathrm{PGO}} - c_k^{\mathrm{scale}} \rVert$ between its pose
after PGO and in $C$, where $c_k$ is the translation of chunk $k$'s accumulated transform. The
median over chunks gives the typical shift while ignoring a few outliers, normalized by the
size of the trajectory:
\begin{equation}
\label{eq:div}
\mathrm{div} = \frac{\mathrm{med}_k \, \lVert c_k^{\mathrm{PGO}} - c_k^{\mathrm{scale}} \rVert}{\mathrm{extent}(c^{\mathrm{scale}})},
\end{equation}
with $\mathrm{extent}(c^{\mathrm{scale}})$ the overall spatial size of $C$. The result is that
shift as a fraction of the trajectory's size, so one threshold applies across sequences of any
scale. \method{} keeps the pose-graph solution when $\mathrm{div} \le \tau_{\mathrm{div}}$
($\tau_{\mathrm{div}}=0.15$) and falls back to $C$ otherwise.

\noindent\textbf{Threshold Selection.}
The pose stage uses two constants, $\kappa=3$ at the gate and $\tau_{\mathrm{div}}=0.15$
at the check, while the scale stage uses none. $\kappa$ is a robust cutoff at three times the median residual; genuine and false candidates overlap in $e_{ij}$, so any moderate multiplier serves. For $\tau_{\mathrm{div}}$, a single loop-rich sequence suffices: on
\texttt{bonn\_static} of Bonn RGB-D Dynamic dataset~\citep{palazzolo2019iros}, a healthy pose graph scores $\mathrm{div}=0.109$ while the same graph without the gate diverges to $0.277$, and $\tau_{\mathrm{div}}=0.15$ remains inside that gap. The constants are fixed on the single sequence and never tuned again; thus, we exclude Bonn from the evaluation.

\section{Experiments}
\label{sec:experiments}

\subsection{Setup}

\begin{table*}[t]
\centering
{\fontsize{7.2pt}{8.6pt}\selectfont\setlength{\tabcolsep}{1.0pt}
\begin{tabularx}{\textwidth}{lcc*{22}{C}c*{5}{C}}
\toprule
\multirow{3}{*}[-1.5ex]{Method} & \multicolumn{24}{c}{\textbf{OpenLORIS} (22)} & \multicolumn{6}{c}{\textbf{ScaRF-ORI} (5)} \\
\cmidrule(lr){2-25}\cmidrule(l){26-31}
 & \cellcolor{tablegray} & \cellcolor{tablegray} & \multicolumn{2}{c}{cafe} & \multicolumn{5}{c}{corridor} & \multicolumn{5}{c}{home} & \multicolumn{3}{c}{market} & \multicolumn{7}{c}{office} & \cellcolor{tablegray} & \multicolumn{5}{c}{ori} \\
\cmidrule(lr){4-5}\cmidrule(lr){6-10}\cmidrule(lr){11-15}\cmidrule(lr){16-18}\cmidrule(lr){19-25}\cmidrule(l){27-31}
 & \cellcolor{tablegray}\textbf{Avg*} & \cellcolor{tablegray}\textbf{Avg} & 1 & 2 & 1 & 2 & 3 & 4 & 5 & 1 & 2 & 3 & 4 & 5 & 1 & 2 & 3 & 1 & 2 & 3 & 4 & 5 & 6 & 7 & \cellcolor{tablegray}\textbf{Avg} & 1 & 2 & 3 & 4 & 5 \\
\midrule
DROID & \cellcolor{tablegray}2.86 & \cellcolor{tablegray}3.97 & 0.94 & 3.20 & 24.3 & 10.9 & 5.63 & 1.42 & 19.9 & 2.52 & 0.60 & 0.56 & 1.43 & 0.26 & 1.46 & 6.45 & 5.69 & \textbf{0.06} & \textbf{0.07} & 0.03 & \textbf{0.15} & 0.37 & 0.25 & 1.06 & \cellcolor{tablegray}1.63 & 2.65 & 2.65 & \textbf{0.13} & 2.68 & \textbf{0.02} \\
\midrule
VGGT-L & \cellcolor{tablegray}4.64 & \cellcolor{tablegray}5.35 & 2.06 & 2.54 & 22.0 & 14.5 & 4.22 & 5.08 & 20.5 & 1.69 & 0.90 & 1.29 & 1.39 & 0.40 & 13.2 & 23.2 & 2.81 & 0.17 & 0.20 & 0.04 & 0.40 & 0.55 & 0.14 & 0.28 & \cellcolor{tablegray}0.66 & 2.18 & 0.29 & 0.24 & 0.29 & 0.30 \\
Swift & \cellcolor{tablegray}4.33 & \cellcolor{tablegray}5.57 & 2.04 & 2.84 & 21.6 & 15.3 & 4.28 & 2.81 & 20.6 & 2.36 & 1.19 & 1.48 & 1.41 & 0.39 & 11.9 & 18.3 & 14.4 & 0.15 & 0.14 & 0.04 & 0.38 & 0.47 & 0.27 & 0.30 & \cellcolor{tablegray}0.38 & \textbf{0.55} & 0.36 & 0.23 & 0.44 & 0.30 \\
LoGeR & \cellcolor{tablegray}1.08 & \cellcolor{tablegray}\textemdash & 0.66 & 0.75 & F & \textbf{2.71} & 2.61 & 1.17 & 5.52 & \textbf{0.93} & \textbf{0.52} & 0.55 & 0.52 & 0.36 & 1.89 & \textbf{2.28} & F & 0.08 & 0.13 & \textbf{0.02} & 0.28 & 0.46 & \textbf{0.10} & 0.12 & \cellcolor{tablegray}\textemdash & F & 0.89 & F & F & 1.06 \\
\midrule
\rowcolor{oursgreen}\textbf{\method{}} & \textbf{0.83} & \textbf{1.46} & \textbf{0.30} & \textbf{0.43} & \textbf{12.8} & 3.28 & \textbf{1.85} & \textbf{0.63} & \textbf{1.92} & \textbf{0.93} & 1.66 & \textbf{0.44} & \textbf{0.30} & \textbf{0.25} & \textbf{1.32} & 2.46 & \textbf{2.61} & 0.11 & 0.12 & 0.03 & 0.23 & \textbf{0.16} & 0.15 & \textbf{0.09} & \textbf{0.30} & 0.65 & \textbf{0.23} & 0.18 & \textbf{0.24} & 0.19 \\
\bottomrule
\end{tabularx}
\\[3pt]
\begin{tabularx}{\textwidth}{lc*{11}{C}c*{10}{C}}
\toprule
\multirow{3}{*}[-1.5ex]{Method} & \multicolumn{12}{c}{\textbf{EuRoC} (11)} & \multicolumn{11}{c}{\textbf{TUM RGB-D} (10)} \\
\cmidrule(lr){2-13}\cmidrule(l){14-24}
 & \cellcolor{tablegray} & \multicolumn{5}{c}{MH} & \multicolumn{3}{c}{V1} & \multicolumn{3}{c}{V2} & \cellcolor{tablegray} & \multicolumn{4}{c}{fr1} & fr2 & \multicolumn{4}{c}{fr2 pioneer} & fr3 \\
\cmidrule(lr){3-7}\cmidrule(lr){8-10}\cmidrule(lr){11-13}\cmidrule(lr){15-18}\cmidrule(lr){19-19}\cmidrule(lr){20-23}\cmidrule(l){24-24}
 & \cellcolor{tablegray}\textbf{Avg} & 1 & 2 & 3 & 4 & 5 & 1 & 2 & 3 & 1 & 2 & 3 & \cellcolor{tablegray}\textbf{Avg} & desk & desk2 & floor & room & desk & 360 & slam & slam2 & slam3 & office \\
\midrule
DROID & \cellcolor{tablegray}\textbf{0.06} & \textbf{0.04} & \textbf{0.04} & \textbf{0.05} & \textbf{0.06} & \textbf{0.06} & \textbf{0.09} & \textbf{0.07} & \textbf{0.10} & \textbf{0.07} & \textbf{0.06} & \textbf{0.07} & \cellcolor{tablegray}0.45 & \textbf{0.02} & 0.06 & \textbf{0.04} & \textbf{0.10} & \textbf{0.11} & 1.06 & 0.56 & 1.59 & 0.94 & \textbf{0.04} \\
\midrule
VGGT-L & \cellcolor{tablegray}2.01 & 2.04 & 1.78 & 1.95 & 3.76 & 3.96 & 1.44 & 1.63 & 1.34 & 1.40 & 1.61 & 1.24 & \cellcolor{tablegray}0.40 & 0.06 & 0.06 & 0.11 & 0.17 & 0.26 & 0.31 & 0.56 & 0.50 & 1.26 & 0.71 \\
Swift & \cellcolor{tablegray}\hphantom{$^{\dagger}$}1.78$^{\dagger}$ & 1.15 & 0.97 & 1.64 & 3.39 & 4.26 & 1.05 & F & 1.35 & F & 1.50 & 0.69 & \cellcolor{tablegray}\hphantom{$^{\dagger}$}0.39$^{\dagger}$ & F & 0.04 & 0.20 & 0.12 & 0.35 & 0.25 & 0.44 & 0.61 & 1.32 & 0.19 \\
LoGeR & \cellcolor{tablegray}2.19 & 2.55 & 1.86 & 3.33 & 3.82 & 3.66 & 0.99 & 1.74 & 1.47 & 1.43 & 1.51 & 1.77 & \cellcolor{tablegray}\hphantom{$^{\dagger}$}0.37$^{\dagger}$ & 0.13 & 0.04 & 0.10 & 0.13 & F & 0.49 & 1.12 & \textbf{0.44} & 0.55 & 0.37 \\
\midrule
\rowcolor{oursgreen}\textbf{\method{}} & 1.50 & 1.60 & 1.25 & 1.14 & 1.57 & 3.68 & 0.79 & 1.76 & 1.29 & 0.74 & 1.04 & 1.62 & \textbf{0.18} & 0.03 & \textbf{0.03} & 0.12 & 0.35 & 0.12 & \textbf{0.15} & \textbf{0.26} & 0.47 & \textbf{0.19} & 0.07 \\
\bottomrule
\end{tabularx}
}
\caption{Indoor ATE RMSE (m) on all 48 sequences. Best results are bold. F: failure. $^{\dagger}$Mean over completed sequences only (not bolded). \textemdash: fails on more than half of the sequences. Avg*: the 20 sequences every system completes. Columns are sequence indices, e.g., corridor 4 = \textit{corridor1-4}.}
\label{tab:indoor}
\end{table*}

\begin{table*}[t]
\centering
{\fontsize{6.4pt}{7.7pt}\selectfont\setlength{\tabcolsep}{0.6pt}
\begin{tabularx}{\textwidth}{lcc cCc*{8}{C} c*{4}{C}cc*{5}{C}c*{7}{C}}
\toprule
\multirow{3}{*}[-1.5ex]{Method} & \multicolumn{13}{c}{\textbf{KITTI} (11)} & \multicolumn{12}{c}{\textbf{M2DGR} (11)} & \multicolumn{8}{c}{\textbf{Oxford Spires} (7)} \\
\cmidrule(lr){2-14}\cmidrule(lr){15-26}\cmidrule(l){27-34}
 & \cellcolor{tablegray} & \cellcolor{tablegray} & \multicolumn{11}{c}{sequence} & \cellcolor{tablegray} & door & \multicolumn{3}{c}{gate} & \multicolumn{3}{c}{hall} & \multicolumn{2}{c}{room} & \multicolumn{2}{c}{street} & \cellcolor{tablegray} & bodl & \multicolumn{2}{c}{chch} & \multicolumn{2}{c}{keble} & \multicolumn{2}{c}{obsv} \\
\cmidrule(lr){4-14}\cmidrule(lr){16-16}\cmidrule(lr){17-19}\cmidrule(lr){20-22}\cmidrule(lr){23-24}\cmidrule(lr){25-26}\cmidrule(lr){28-28}\cmidrule(lr){29-30}\cmidrule(lr){31-32}\cmidrule(l){33-34}
 & \cellcolor{tablegray}\textbf{Avg*} & \cellcolor{tablegray}\textbf{Avg} & 00 & 01 & 02 & 03 & 04 & 05 & 06 & 07 & 08 & 09 & 10 & \cellcolor{tablegray}\textbf{Avg} & 1 & 1 & 2 & 3 & 1 & 2 & 3 & 1 & 2 & 1 & 2 & \cellcolor{tablegray}\textbf{Avg} & 2 & 2 & 3 & 2 & 3 & 1 & 2 \\
\midrule
DROID & \cellcolor{tablegray}57.0 & \cellcolor{tablegray}59.7 & 92.1$^{\mathsection}$\, & 86.3 & 108$^{\mathsection}$\, & 3.58 & \textbf{1.47} & 62.5 & 55.7 & 15.0 & 97.7 & 106 & 27.8 & \cellcolor{tablegray}\hphantom{$^{\dagger}$}5.65$^{\dagger}$ & 7.59 & 10.7 & \textbf{7.76} & 4.89 & 4.85 & 0.43 & 3.28 & 0.77 & \textbf{0.19} & 16.1 & F & \cellcolor{tablegray}19.3 & 31.2 & 30.7 & 13.2 & 15.0 & 11.3 & 17.0 & 16.6 \\
\midrule
VGGT-L & \cellcolor{tablegray}22.4 & \cellcolor{tablegray}25.7 & \textbf{8.66} & 58.2 & 53.0 & 8.71 & 4.21 & 9.84 & 4.67 & \textbf{2.65} & 73.0 & 31.9 & 27.8 & \cellcolor{tablegray}\hphantom{$^{\dagger}$}5.72$^{\dagger}$ & 4.67 & 2.53 & 19.2 & 20.9 & 0.84$^{\ddagger}$\, & 1.24$^{\ddagger}$\, & 0.64 & 0.79 & 0.65 & F & F & \cellcolor{tablegray}10.3 & 18.0 & 22.0 & 5.03 & 2.47 & 16.2 & 3.96 & 4.73 \\
Swift & \cellcolor{tablegray}23.0 & \cellcolor{tablegray}31.2 & 9.54 & 113 & 56.4 & 10.4 & 5.25 & 12.1 & 8.41 & 3.62 & 68.4 & 31.0 & 25.0 & \cellcolor{tablegray}\hphantom{$^{\dagger}$}6.01$^{\dagger}$ & 7.88 & 3.10 & 12.8 & 20.5 & 1.01$^{\ddagger}$\, & 1.21$^{\ddagger}$\, & 0.88 & 0.81 & F & F & F & \cellcolor{tablegray}8.91 & 32.5 & 11.3 & \textbf{1.25} & 2.70 & 3.78 & 5.88 & 5.03 \\
LoGeR & \cellcolor{tablegray}23.5 & \cellcolor{tablegray}\textbf{25.2} & 62.3$^{\mathsection}$\, & \textbf{41.6} & \textbf{38.5} & 4.87 & 1.81 & 41.1 & 13.8 & 16.1 & 26.2 & \textbf{22.2} & \textbf{8.62} & \cellcolor{tablegray}\textemdash & F & \textbf{2.42} & F & F & F & 0.98 & 1.12 & 0.79 & 0.46 & F & F & \cellcolor{tablegray}\textemdash & F & F & 1.60 & F & 2.91 & F & 7.77 \\
\midrule
\rowcolor{oursgreen}\textbf{\method{}} & \textbf{13.3} & \textbf{25.2} & 13.2 & 144 & 43.0 & \textbf{2.60} & 2.90 & \textbf{7.30} & \textbf{4.27} & 5.40 & \textbf{20.6} & 24.5 & 8.79 & \textbf{5.31} & \textbf{2.55} & 2.44 & 12.1 & \textbf{2.13} & \textbf{0.55} & \textbf{0.40} & \textbf{0.31} & \textbf{0.67} & 0.21 & \textbf{7.06} & \textbf{29.9} & \textbf{3.84} & \textbf{11.2} & \textbf{6.06} & 1.27 & \textbf{2.15} & \textbf{2.48} & \textbf{1.61} & \textbf{2.10} \\
\bottomrule
\end{tabularx}
}
\caption{Outdoor ATE RMSE (m) on all 29 sequences. Best results are bold. F: failure. $^{\dagger}$Mean over completed sequences only (not bolded). \textemdash: fails on more than half of the sequences. Avg*: excludes the high-speed KITTI-01. $^{\ddagger}$Collapsed Umeyama scale. $^{\mathsection}$Authors' published value (beyond our 32\,GB GPU). Spires: bodl/chch/obsv = bodleian/christchurch/observatory. Per-sequence results for the scale stage alone: Appendix~\ref{app:fulltable}.}
\label{tab:outdoor}
\end{table*}

\noindent\textbf{Datasets.}
We evaluate on seven benchmarks (4 indoors and 3 outdoors), 77 sequences in total: OpenLORIS (degenerate indoor, 22)~\citep{shi2019openlorisscene}, EuRoC (MAV, 11)~\citep{burri2016euroc}, TUM RGB-D (room-scale indoor, 10)~\citep{sturm2012tum}, ScaRF-ORI (indoor walking, 5)~\citep{scarfslam}, KITTI (driving, 11)~\citep{geiger2012kitti}, M2DGR (ground robot, 11)~\citep{yin2021m2dgr}, and Oxford Spires (outdoor walking, 7)~\citep{tao2025spires}.

\noindent\textbf{Metric and Baselines.}
We report ATE RMSE (m) after Umeyama alignment on translation. We compare \method{} against
VGGT-Long~\citep{vggtlong}, SwiftVGGT~\citep{swiftvggt}, LoGeR~\citep{loger}, and
DROID-SLAM~\citep{teed2021droid}.

\noindent\textbf{Implementation.}
We use chunks of 60 frames with 30-frame overlap. The fixed back-end constants of the
pose stage are $\kappa=3$ and $\tau_{\mathrm{div}}=0.15$. For the evaluation, we use a
single RTX 5090 (32\,GB) GPU and 64\,GB RAM.

\subsection{Comparison with Baselines}

\noindent\textbf{Main Comparison.}
\begin{figure*}[t]
\centering
\includegraphics[width=\textwidth]{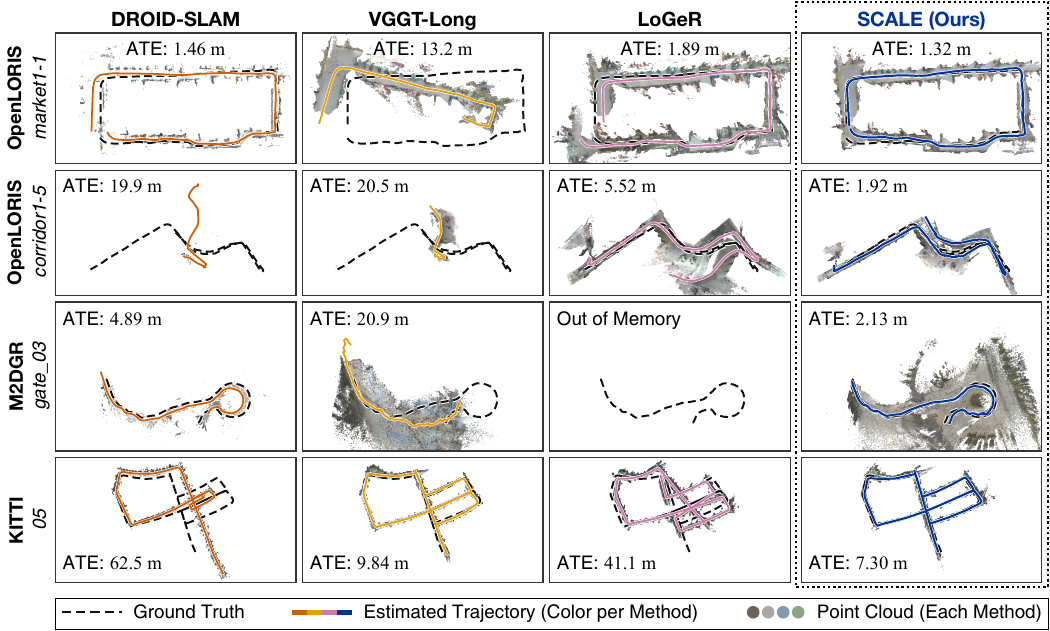}
\caption{Estimated trajectories (colored) against ground truth (dashed), each drawn over the
point cloud that the same method reconstructs. Every baseline breaks down on at least two of
the four sequences (large drift or out of memory), while \method{} has the lowest ATE on all
four. More sequences: Appendix~\ref{app:trajviz}.}
\label{fig:gallery}
\end{figure*}
Tables~\ref{tab:indoor} and \ref{tab:outdoor} list every sequence and Fig.~\ref{fig:gallery} shows representative trajectories; the shaded columns are the benchmark means. \method{} completes all 77 sequences; no other system completes them all.

Among systems that complete a benchmark, \method{} has the lowest mean on six of the seven datasets. The exception is EuRoC, where the optimization-based DROID-SLAM reaches 0.06\,m, although its KITTI mean is 59.7\,m and it fails both street sequences. The margin is widest where scale drift is largest. On OpenLORIS, \method{} means 1.46 against 5.57 (SwiftVGGT) and 5.35 (VGGT-Long), and leads LoGeR on the shared subset (Avg$^{*}$); on \textit{corridor1-5} the gap against the chunk-based baselines reaches $10.7\times$. On KITTI the full mean is dominated by \textit{KITTI-01}, the high-speed sequence on which the shared GFM backbone itself drifts by 192\,m; excluding it (Avg$^{*}$, the convention of VGGT-Long) \method{} reaches 13.3 against 22.4--23.5 for every other system, while over all 11 sequences \method{} ties LoGeR at 25.2.

Only \method{} completes the M2DGR benchmark. On its longest sequence (\textit{street\_02}, 18{,}265 frames) all four baselines fail, each on a different resource: SwiftVGGT and LoGeR on RAM, VGGT-Long on disk, DROID-SLAM on a tensor-size limit; \method{} finishes at 29.9\,m over 1.45\,km, and reaches 7.06\,m on \textit{street\_01} against DROID-SLAM's 16.1, the only baseline to complete it. All systems run under the same hardware budget. Our back-end adds around 2.1\,s of CPU time per sequence, with a peak GPU memory of 8.9\,GB on \textit{street\_02} (details in Appendix~\ref{app:algorithm}).

\begin{table}[t]
\centering
{\small\setlength{\tabcolsep}{3pt}
\resizebox{\columnwidth}{!}{%
\begin{tabular}{@{}lrrrrrrrr@{}}
\toprule
 & \textbf{Avg} & OpenL. & ScaRF & EuRoC & TUM & KITTI & M2DGR & Spires \\
\midrule
native chain & 11.6 & 2.04 & 0.77 & 2.23 & 0.25 & 39.7 & 29.2 & 8.66 \\
\midrule
\rowcolor{tablegray}[0pt][0pt]
\multicolumn{9}{@{}l@{}}{\textit{Sim(3) pose graph (PGO) over all loop candidates}} \\
PGO, no kernel & 33.0 & 7.83 & 0.30 & 1.09 & 0.66 & 167 & 33.7 & 19.6 \\
\;+ Huber & 27.1 & 7.26 & 0.30 & 1.08 & 0.52 & 131 & 33.6 & 13.3 \\
\;+ Cauchy & 25.4 & 6.78 & 0.30 & \textbf{1.07} & 0.43 & 128 & 30.5 & 6.09 \\
\;+ DCS & 23.2 & 6.40 & 0.30 & 1.08 & \textbf{0.18} & 116 & 29.7 & 4.40 \\
\midrule
\rowcolor{oursgreen}\textbf{\method{}} & \textbf{5.38} & \textbf{1.46} & 0.30 & 1.50 & \textbf{0.18} & \textbf{25.2} & \textbf{5.31} & \textbf{3.84} \\
\bottomrule
\end{tabular}}}
\caption{Conventional loop closure on the same chunk chain and loop candidates as \method{}: mean ATE (m) per benchmark and over all 77 sequences (Avg). The pose graph (Eq.~\ref{eq:pgo}) runs over all candidates without the gate and the divergence check, and the kernels use their standard tuning constants. Bold: lowest value; ScaRF is a tie.}
\label{tab:robustpgo}
\end{table}

\noindent\textbf{Comparison with Robust Pose Graphs.}
Table~\ref{tab:robustpgo} applies conventional loop closure to the same chunk chain and the same loop candidates: one Sim(3) pose graph over all candidates, without a kernel and with the Huber~\citep{huber1964robust}, Cauchy~\citep{black1996unification}, and dynamic covariance scaling (DCS)~\citep{agarwal2013dcs} kernels at their standard tuning constants. Without a kernel the mean error rises from 11.6 to 33.0\,m. The kernels lower it to 23.2 to 27.1\,m, still above the native chain: on OpenLORIS and KITTI every kernel stays far above the native error (6.40 to 7.26 against 2.04\,m, and 116 to 131 against 39.7\,m), and no kernel lowers M2DGR below the native 29.2\,m. \method{} reaches 5.38\,m from the same candidates. On EuRoC, where the pose graph without a kernel already improves the native chain, the baselines are lower than \method{} (1.07 to 1.09 against 1.50\,m).

\subsection{Ablations and Analysis}

\noindent\textbf{Loop Verification Ablation.}
\begin{table}[t]
\centering
{\fontsize{8pt}{9.5pt}\selectfont\setlength{\tabcolsep}{2.5pt}
\begin{tabular*}{\columnwidth}{@{\extracolsep{\fill}}lcccccc@{}}
\toprule
\multirow{2}{*}[-0.6ex]{Scale Stage Input} & \multicolumn{2}{c}{Benchmark Mean} & \multicolumn{4}{c}{Most Contaminated Environments} \\
\cmidrule(lr){2-3}\cmidrule(l){4-7}
 & OpenL. & Spires & \textit{mkt1-1} & \textit{mkt1-2} & \textit{obsv\_01} & \textit{chch\_02} \\
\midrule
All candidates & \textbf{1.43} & \textbf{4.77} & \textbf{1.40} & \textbf{2.21} & \textbf{5.09} & 6.52 \\
SIFT-verified & 1.45 & 5.65 & 1.55 & 2.47 & 6.15 & \textbf{6.34} \\
\bottomrule
\end{tabular*}}
\caption{Loop verification ablation over OpenLORIS (22) and Oxford Spires (7): scale-stage ATE (m) with all retrieval loop candidates versus SIFT-verified candidates only.}
\label{tab:verif}
\end{table}
The SIFT check of Section~\ref{sec:method} bounds compute, not correctness; this ablation
measures whether verification contributes. On all 29 sequences of the two benchmarks where
retrieval contamination concentrates (OpenLORIS and Oxford Spires), we run the scale stage
with all retrieval candidates and with only those passing the SIFT check. Verification
degrades both benchmark means and three of the four most contaminated environments
(Table~\ref{tab:verif}): it removes genuine far candidates along with false ones, and the
scale stage tolerates both. The degradation is largest on Oxford Spires, an outdoor walking
benchmark where the camera revisits a place from a wide baseline, so genuine loops fail the
epipolar check. Appendix~\ref{app:verif29} provides the per-sequence split.

\begin{table}[t]
\centering
{\fontsize{7.5pt}{9pt}\selectfont\setlength{\tabcolsep}{1.2pt}
\begin{tabularx}{\columnwidth}{X*{8}{c}}
\toprule
Variant & OpenL. & ScaRF & EuRoC & TUM & KITTI & KITTI* & M2DGR & Spires \\
\midrule
Native chain & 2.04 & 0.77 & 2.23 & 0.25 & 39.7 & 24.4 & 29.2 & 8.66 \\
Scale only & \textbf{1.45} & 0.71 & 1.94 & 0.21 & 27.5 & 15.9 & \textbf{5.17} & 5.65 \\
Pose only & 2.29 & \textbf{0.30} & 2.19 & 0.23 & 38.3 & 22.9 & 28.7 & 7.27 \\
\midrule
\rowcolor{oursgreen}
\mbox{\textbf{\method{} (full)}} & 1.46 & \textbf{0.30} & \textbf{1.50} & \textbf{0.18} & \textbf{25.2} & \textbf{13.3} & 5.31 & \textbf{3.84} \\
\bottomrule
\end{tabularx}}
\caption{Stage ablation: mean ATE (m) per benchmark with one stage removed. ``Pose only'' runs the gate (Eq.~\ref{eq:gate}), the pose graph (Eq.~\ref{eq:pgo}), and the divergence check (Eq.~\ref{eq:div}) against the native chain instead of the scale-corrected chain. KITTI* excludes KITTI-01 as in Table~\ref{tab:outdoor}.}
\label{tab:ablation}
\end{table}

\noindent\textbf{Cascade Ablation.}
Table~\ref{tab:ablation} removes one stage at a time. The scale stage alone already improves every benchmark and recovers most of the correction on the drift-dominated ones (M2DGR 29.2 to 5.17, KITTI$^{*}$ 24.4 to 15.9). The pose stage alone does not, and on OpenLORIS it degrades the native chain: without the scale-corrected chain as reference, the gate (Eq.~\ref{eq:gate}) measures candidate consistency against a drifted chain. The full back-end adds the pose gain where contamination is absent (ScaRF 0.71 to 0.30, EuRoC 1.94 to 1.50), improving or tying the native chain on 71 of the 77 sequences and degrading six sequences by at most 1.2\,m (Appendix~\ref{app:failures}). Without the gate and the divergence check, the same pose graph ends above the native chain (33.0 against 11.6\,m, Table~\ref{tab:robustpgo}).

\begin{table}[t]
\centering
{\fontsize{8pt}{9.5pt}\selectfont\setlength{\tabcolsep}{2.5pt}
\begin{tabular*}{\columnwidth}{@{\extracolsep{\fill}}lccccc@{}}
\toprule
Sequence & False (\%) & Native & Genuine only & False only & All \\
\midrule
\rowcolor{tablegray}
\multicolumn{6}{@{}l@{}}{\textit{Indoor}} \\
corridor1-4 & 31 & 0.75 & 0.76 & \textbf{0.63} & \textbf{0.63} \\
corridor1-5 & 32 & 6.08 & 2.56 & 2.68 & \textbf{1.92} \\
market1-1 & 1 & 6.65 & 4.46 & 2.93 & \textbf{1.55} \\
market1-2 & 33 & 2.98 & 4.48 & \textbf{2.42} & 2.46 \\
market1-3 & 5 & 5.76 & 3.05 & 3.69 & \textbf{2.99} \\
\rowcolor{tablegray}
\multicolumn{6}{@{}l@{}}{\textit{Outdoor walking}} \\
street\_01 & 55 & 128 & 114 & 6.55 & \textbf{6.23} \\
christchurch\_02 & 7 & 12.4 & 7.59 & 6.98 & \textbf{6.34} \\
keble\_02 & 1 & 6.04 & 4.20 & 3.06 & \textbf{2.32} \\
keble\_03 & 1 & 5.94 & \textbf{3.51} & 4.14 & \textbf{3.51} \\
observatory\_02 & 2 & 7.53 & 6.74 & 7.50 & \textbf{6.61} \\
\rowcolor{tablegray}
\multicolumn{6}{@{}l@{}}{\textit{Driving}} \\
KITTI-02 & 74 & 65.3 & 56.9 & \textbf{39.9} & 43.0 \\
\bottomrule
\end{tabular*}}
\caption{Scale-stage ATE (m) by candidate subset. False (\%): share of unambiguously false candidates (over 30\,m apart by ground truth) among the candidates of the full system; genuine: under 10\,m apart. Bold marks the lowest value.}
\label{tab:falseonly}
\end{table}

\noindent\textbf{False Loops as Scale Measurements.}
Table~\ref{tab:falseonly} isolates what the false candidates contribute. On eleven sequences that contain unambiguously false candidates, we run the scale stage on the genuine candidates only, on the false candidates only, and on all candidates. The false candidates alone improve the native chain on all eleven sequences, by 40\% on average against 21\% for the genuine candidates alone; on \textit{street\_01} they take the error from 128 to 6.55\,m, where the genuine candidates reach 114\,m. Using all candidates gives the lowest error on nine of the eleven. A false loop therefore measures the accumulated scale drift, which is why \method{} keeps every loop candidate.

\begin{table}[t]
\centering
{\fontsize{7.5pt}{9pt}\selectfont\setlength{\tabcolsep}{2pt}
\begin{tabularx}{\columnwidth}{X*{7}{c}}
\toprule
Backbone & OpenL. & TUM & EuRoC & ScaRF & M2DGR & Spires & KITTI \\
\midrule
Pi3 & 6.65 & 0.13 & 4.53 & 0.85 & 1.33 & 6.61 & 18.91 \\
\rowcolor{oursgreen}\mbox{\;+ our back-end} & \textbf{1.32} & \textbf{0.07} & \textbf{1.57} & \textbf{0.23} & \textbf{0.31} & \textbf{1.61} & \textbf{7.30} \\
\midrule
VGGT & 14.09 & 0.86 & 4.83 & 1.26 & 1.72 & 13.97 & 40.23 \\
\rowcolor{oursgreen}\mbox{\;+ our back-end} & \textbf{6.70} & \textbf{0.16} & \hphantom{$^{\dagger}$}\textbf{3.56}$^{\dagger}$ & \textbf{0.28} & \hphantom{$^{\dagger}$}\textbf{1.58}$^{\dagger}$ & \textbf{3.00} & \textbf{9.44} \\
\midrule
VGGT-$\Omega$ & 4.52 & 0.39 & 5.35 & 1.67 & 1.40 & 13.06 & 47.87 \\
\rowcolor{oursgreen}\mbox{\;+ our back-end} & \textbf{1.12} & \textbf{0.07} & \hphantom{$^{\dagger}$}\textbf{4.64}$^{\dagger}$ & \textbf{0.16} & \hphantom{$^{\dagger}$}\textbf{1.29}$^{\dagger}$ & \textbf{1.97} & \textbf{2.67} \\
\bottomrule
\end{tabularx}}
\caption{Backbone transfer: ATE (m) before and after our back-end on \textit{market1-1},
\textit{fr3\_long\_office}, \textit{MH\_04}, \textit{ori\_r02}, \textit{hall\_03}, \textit{observatory\_01}, and \textit{kitti\_05}.
$^{\dagger}$The divergence check rejects the pose graph.}
\label{tab:backbone3}
\end{table}

\noindent\textbf{Backbone Transfer.}
We run the same back-end on three GFM backbones, Pi3, VGGT, and VGGT-$\Omega$ (Table~\ref{tab:backbone3}). Our approach improves every backbone on all seven sequences shown, with a per-backbone median gain of 73 to 82\%. No backbone is best natively: VGGT-$\Omega$ leads on \textit{market1-1}, Pi3 on \textit{hall\_03} and \textit{kitti\_05}. The correction transfers to all three, reducing VGGT-$\Omega$'s error on \textit{kitti\_05} from 47.87 to 2.67\,m, the largest gain.

\noindent\textbf{Retrieval Descriptor.}
Our 128-D descriptor needs no training and stays within 0.05 of the R@5 of SALAD~\citep{izquierdo2024salad} (8448-D, trained) on six of the seven benchmarks; SALAD leads by 0.11 on Oxford Spires (Appendix~\ref{app:retrieval}).

\subsection{Limitations}
\label{sec:limitations}
The divergence check (Eq.~\ref{eq:div}) measures how far the pose graph shifts the chunk positions, not whether the shift lowers the error, so a small shift can pass even when it worsens the result. The scale stage has the opposite limit: its correction is proportional to the measured misclosure, so with little drift the correction is mostly measurement error. The gate (Eq.~\ref{eq:gate}) keeps the candidates nearest the median, dropping a few genuine loops when almost none are false.

\section{Conclusion}
\label{sec:conclusion}
We have identified the scale--pose asymmetry of chunk-based GFM SLAM: a false loop is wrong in pose by up to the environment size, while its scale error stays small. \method{} builds on it: scale is corrected in closed form from all loop candidates, and pose is then optimized behind an input gate and an output check. On 77 sequences from seven benchmarks, it completes every sequence with the lowest mean error on six benchmarks, and false candidates alone improve the native chain on all eleven sequences tested. Future work will replace the displacement-based output check with an accuracy-aware one and extend \method{} to online operation.

\section*{Acknowledgments}
This work was supported by the National Research Foundation of Korea (NRF) grant funded by the Korean government (MSIT) (Grant Nos. RS-2024-00423362, RS-2024-00461409, and RS-2026-25551458).

\bibliography{references}

\clearpage
\setcounter{dbltopnumber}{3}
\setcounter{topnumber}{3}
\renewcommand{\dbltopfraction}{0.95}
\renewcommand{\topfraction}{0.95}
\renewcommand{\floatpagefraction}{0.85}

\twocolumn[{%
\centering
{\LARGE\bfseries Technical Supplement}\\[6pt]
{\large \method{}: Closing Scale Drift with Contamination-Agnostic Loop Closures in Geometric Foundation Model SLAM}\\[4pt]
\captionof*{table}{\textbf{Notation} used in this appendix.}
{\small\setlength{\tabcolsep}{6pt}\renewcommand{\arraystretch}{1.15}
\begin{tabular}{@{}l p{0.66\textwidth} l@{}}
\toprule
Symbol & Meaning & Defined in \\
\midrule
\rowcolor{tablegray}[0pt][0pt]
\multicolumn{3}{@{}l@{}}{\textit{Front end}} \\
$T_k = (s_k, R_k, t_k)$ & chunk-to-chunk link $k$: the $\mathrm{Sim}(3)$ transform that maps chunk $k{+}1$ into the frame of chunk $k$ & Eq.~1 \\
$(i,j) \in \mathcal{L}$, $N$ & loop candidate joining chunks $i$ and $j$; $\mathcal{L}$ is the set of all loop candidates and $N = |\mathcal{L}|$ & Sec.~3.1 \\
$\hat{s}_{ij}$ & loop measurement of the relative scale between chunks $i$ and $j$, from one joint re-inference & Sec.~3.1 \\
\rowcolor{tablegray}[0pt][0pt]
\multicolumn{3}{@{}l@{}}{\textit{Scale stage and Proposition~1}} \\
$d_k$ & link-scale error of link $k$: $d_k = \log s_k^{\star} - \log s_k$, with $s_k^{\star}$ the true scale of the link & Eq.~2 \\
$m_{ij}$ & scale misclosure of loop candidate $(i,j)$: the loop measurement $\log \hat{s}_{ij}$ minus the chain prediction $\sum_{k=i}^{j-1} \log s_k$ & Eq.~3 \\
$\delta_{ij}$ & loop-scale error of loop candidate $(i,j)$: the part of $m_{ij}$ that is not accumulated drift & Eq.~3 \\
$\sigma_k$, $\hat{\bm{\sigma}}$ & correction added to $\log s_k$; the solution of Eq.~4, one correction per link & Eq.~4 \\
$A$, $\mathbf{m}$ & 0/1 matrix whose row $(i,j)$ marks the links $i \le k < j$; the stacked misclosures & Eq.~4 \\
$\epsilon$ & fraction of false candidates among the $N$ loop candidates & Prop.~1 \\
$\Delta$ & scene-scale variation of the environment: the median log scale difference between two randomly chosen places of the same sequence (measured per environment in Appendix~\ref{app:symmetry}) & Prop.~1 \\
$\mathbf{b}$, $V$ & contamination bias of $\hat{\bm{\sigma}}$; variance of each component of $\hat{\bm{\sigma}}$ & Prop.~1 \\
$c$ & constant of the bias bound; this appendix derives $c = c_A \sqrt{L}$ & Prop.~1 \\
$L$ & largest number of links that a single loop candidate spans & this appendix \\
$c_A$ & coverage constant $N/(1+\lambda^{+}_{\min})$, with $\lambda^{+}_{\min}$ the smallest positive eigenvalue of $A^{\!\top}\!A$: how evenly the loop candidates cover the chain & this appendix \\
\rowcolor{tablegray}[0pt][0pt]
\multicolumn{3}{@{}l@{}}{\textit{Pose stage}} \\
$C$ & corrected chain after the scale stage & Eq.~5 \\
$\kappa$ & multiplier of the consistency gate, $\kappa = 3$ & Eq.~6 \\
$\mathrm{div}$, $\tau_{\mathrm{div}}$ & displacement of the pose-graph solution from $C$, as a fraction of the trajectory size; its threshold, $\tau_{\mathrm{div}} = 0.15$ & Eq.~8 \\
\bottomrule
\end{tabular}}
\vspace{1.2em}
}]

\appendix
\section{Proof of Proposition~1}
\label{app:proof}

This appendix proves Proposition~1 of the main paper for the estimator of Eq.~4, chain prior included. The notation table above lists the symbols that recur across this appendix.

\medskip
\noindent\textbf{Proposition 1.}
\emph{Let $N$ loop candidates enter Eq.~4, a fraction $\epsilon \in [0,1]$ of them false. Assume the $\delta_{ij}$ are mean-zero for genuine candidates and $|\delta_{ij}| \le \Delta$ for false ones, where $\Delta$ is the scene-scale variation of the environment. Then the contamination bias $\mathbf{b}$ and the variance $V$ satisfy:}
\begin{enumerate}[label=(\roman*),leftmargin=2em,topsep=2pt,itemsep=1pt]
\item \emph{$\|\mathbf{b}\| \le c \cdot \epsilon \cdot \Delta$ for a constant $c$;}
\item \emph{$\mathbf{b} = \bm{0}$ if the false $\delta_{ij}$ are symmetric around zero (equally likely to be $\pm x$);}
\item \emph{$V$ shrinks as $1/N$ at any $\epsilon$, if the $\delta_{ij}$ are independent across candidates with bounded variance and the candidates remain evenly spread over the links as $N$ grows.}
\end{enumerate}
\medskip

\paragraph{Setup.}
Stack the misclosures of all $N$ loop candidates into $\mathbf{m} \in \mathbb{R}^{N}$. By Eq.~3,
\begin{equation}
\mathbf{m} \;=\; A\, \mathbf{d} + \bm{\delta},
\end{equation}
where $\mathbf{d}$ collects the link-scale errors $d_k$ and $\bm{\delta}$ the loop-scale errors $\delta_{ij}$. Eq.~4 then gives $\hat{\bm{\sigma}} = H A^{\!\top} \mathbf{m}$ with $H = (A^{\!\top}\!A + I)^{-1}$. We treat $A$ as fixed and take expectations over the loop-scale errors. Write $\mathcal{F}$ for the $\epsilon N$ false candidates and $L$ for the largest number of links a single candidate spans, so that every row $\mathbf{a}_e$ of $A$ satisfies $\lVert \mathbf{a}_e \rVert_2 \le \sqrt{L}$.

\paragraph{Rank and Uniqueness.}
For $n$ chunks and a candidate graph (chunks as nodes, loop candidates as edges) with $q$ connected components, $\mathrm{rank}(A) = n - q$, and the loop candidates alone determine link $k$ exactly when chunks $k$ and $k{+}1$ lie in the same component. $A$ is rank deficient on all 75 sequences with loop candidates, so $A^{\!\top}\!A$ alone cannot be inverted. With the chain prior, $A^{\!\top}\!A + I$ is positive definite and $H$ always exists. Along an eigenvector of $A^{\!\top}\!A$ with eigenvalue $\lambda$, $H$ has eigenvalue $1/(1+\lambda)$: a direction that the candidates do not observe ($\lambda = 0$) keeps its current scale, and an observed direction is shrunk toward it.

\paragraph{Bias.}
Since $H A^{\!\top}\!A = I - H$ and genuine candidates contribute zero in expectation,
\begin{equation}
\begin{aligned}
\mathbb{E}[\hat{\bm{\sigma}}] - \mathbf{d}
&= -H\mathbf{d} + \mathbf{b}, \\
\mathbf{b} &= H A^{\!\top} \mathbb{E}[\bm{\delta}]
= H \sum_{e \in \mathcal{F}} \mathbf{a}_e \, \mathbb{E}[\delta_e].
\end{aligned}
\end{equation}
The first term is the shrinkage of the chain prior; it contains no loop-scale error and is the same with and without false candidates. The second term is the contamination bias $\mathbf{b}$ of Proposition~1. Every $\mathbf{a}_e$ lies in the row space of $A$, where the eigenvalues of $H$ are at most $1/(1+\lambda^{+}_{\min})$, with $\lambda^{+}_{\min}$ the smallest positive eigenvalue of $A^{\!\top}\!A$; the sum has $\epsilon N$ terms, each of norm at most $\sqrt{L}\,\Delta$ because $|\mathbb{E}[\delta_e]| \le \Delta$. Hence
\begin{equation}
\lVert \mathbf{b} \rVert_2
\;\le\; c_A \sqrt{L}\; \epsilon \cdot \Delta ,
\end{equation}
with the coverage constant $c_A = N/(1+\lambda^{+}_{\min})$, which is Proposition~1(i) with $c = c_A \sqrt{L}$. If the loop-scale errors of the false candidates are symmetric around zero, then $\mathbb{E}[\delta_e] = 0$ for every $e \in \mathcal{F}$ and $\mathbf{b} = \bm{0}$, which is Proposition~1(ii). For any realization of the errors, $\lVert H A^{\!\top} \bm{\delta} \rVert_2 \le \tfrac{1}{2} \lVert \bm{\delta} \rVert_2$, since the singular values of $H A^{\!\top}$ are $s/(1+s^2) \le 1/2$ over the singular values $s$ of $A$. In practice the constant is large ($c_A$ reaches $10^3$ to $2\times10^4$ on the contaminated sequences), so Proposition~1(i) is a structural statement, that the bias is linear in $\epsilon$ and capped by $\Delta$, not a tight numerical estimate.

\paragraph{Variance.}
Assume in addition that the loop-scale errors are independent across loop candidates with $\mathrm{Var}[\delta_e] \le s^2$; for false candidates this follows from $|\delta_e| \le \Delta$. With $\Sigma = \mathrm{Cov}[\bm{\delta}]$,
\begin{equation}
\mathrm{Cov}[\hat{\bm{\sigma}}] = H A^{\!\top} \Sigma A H \preceq s^{2}\, H A^{\!\top}\! A H \preceq \frac{s^{2} c_A}{N}\, I,
\end{equation}
because $H A^{\!\top}\! A H$ has eigenvalue $\lambda/(1+\lambda)^2 \le 1/(1+\lambda)$ along an observed direction and zero along an unobserved one; no Gaussian assumption is used. $V$ is therefore at most $s^2 c_A/N$ and decreases as $1/N$ at every contamination fraction as long as $c_A$ stays bounded, that is, as long as $\lambda^{+}_{\min}/N$ stays bounded away from zero while candidates are added (the spread condition of Proposition~1(iii)). False candidates that match the same aliased place share a scale offset; that component is a common nonzero mean, which the bias bound covers. \hfill $\blacksquare$

\section{Empirical Validation of the Assumptions}
\label{app:symmetry}

This appendix measures, over all seven benchmarks, the two premises that Section~3 of the main paper supplies to Proposition~1: the scene-scale variation is bounded, and the loop-scale error of false candidates is nearly symmetric around zero.

\subsection{Bounded Scene-Scale Variation}
\label{app:bounded}

\begin{table*}[!tp]
\centering
{\small\setlength{\tabcolsep}{3.2pt}
\begin{tabular}{@{}c@{}}
\begin{tabular*}{\textwidth}{@{\extracolsep{\fill}}lrrrrrrrrrrrr@{}}
\toprule
& \multicolumn{12}{c}{\textbf{OpenLORIS} (1 of 2)} \\
\cmidrule(lr){2-13}
& \cellcolor{tablegray}\textbf{Avg} & \textit{cafe1-1} & \textit{cafe1-2} & \textit{corr1-1} & \textit{corr1-2} & \textit{corr1-3} & \textit{corr1-4} & \textit{corr1-5} & \textit{home1-1} & \textit{home1-2} & \textit{home1-3} & \textit{home1-4} \\
\midrule
$\Delta$ & \cellcolor{tablegray}0.37 & 0.31 & 0.48 & 0.47 & 0.43 & 0.31 & 0.34 & 0.44 & 0.44 & 0.39 & 0.52 & 0.50 \\
$|\delta_{ij}|$ & \cellcolor{tablegray}0.06 & -- & -- & 0.03 & 0.18 & -- & 0.07 & 0.03 & -- & -- & -- & -- \\
$n$, false & \cellcolor{tablegray}$\Sigma$\,188 & 0 & 0 & 79 & 7 & 0 & 20 & 37 & 0 & 0 & 0 & 0 \\
\bottomrule
\end{tabular*}
\\[4pt]
\begin{tabular*}{\textwidth}{@{\extracolsep{\fill}}lrrrrrrrrrrr@{}}
\toprule
& \multicolumn{11}{c}{\textbf{OpenLORIS} (2 of 2)} \\
\cmidrule(lr){2-12}
& \cellcolor{tablegray}\textbf{Avg} & \textit{home1-5} & \textit{mkt1-1} & \textit{mkt1-2} & \textit{mkt1-3} & \textit{off1-1} & \textit{off1-2} & \textit{off1-4} & \textit{off1-5} & \textit{off1-6} & \textit{off1-7} \\
\midrule
$\Delta$ & \cellcolor{tablegray}0.37 & 0.55 & 0.26 & 0.17 & 0.22 & 0.24 & 0.32 & 0.37 & 0.24 & 0.34 & 0.39 \\
$|\delta_{ij}|$ & \cellcolor{tablegray}0.06 & -- & -- & 0.03 & 0.03 & -- & -- & -- & -- & -- & -- \\
$n$, false & \cellcolor{tablegray}$\Sigma$\,188 & 0 & 1 & 30 & 14 & 0 & 0 & 0 & 0 & 0 & 0 \\
\bottomrule
\end{tabular*}
\\[4pt]
\begin{tabular*}{\textwidth}{@{\extracolsep{\fill}}lrrrrrrrrrrrr@{}}
\toprule
& \multicolumn{12}{c}{\textbf{M2DGR}} \\
\cmidrule(lr){2-13}
& \cellcolor{tablegray}\textbf{Avg} & \textit{door\_01} & \textit{gate\_01} & \textit{gate\_02} & \textit{gate\_03} & \textit{hall\_01} & \textit{hall\_02} & \textit{hall\_03} & \textit{room\_01} & \textit{room\_02} & \textit{street\_01} & \textit{street\_02} \\
\midrule
$\Delta$ & \cellcolor{tablegray}0.44 & 0.54 & 0.26 & 0.46 & 0.47 & 0.32 & 0.32 & 0.24 & 1.34 & 0.51 & 0.22 & 0.18 \\
$|\delta_{ij}|$ & \cellcolor{tablegray}0.14 & -- & -- & 0.16 & 0.02 & -- & -- & -- & -- & -- & 0.20 & 0.18 \\
$n$, false & \cellcolor{tablegray}$\Sigma$\,557 & 0 & 4 & 78 & 12 & 0 & 0 & 0 & 0 & 0 & 432 & 31 \\
\bottomrule
\end{tabular*}
\\[4pt]
\begin{tabular*}{\textwidth}{@{\extracolsep{\fill}}lrrrrrrrrrrr@{}}
\toprule
& \multicolumn{11}{c}{\textbf{TUM RGB-D}} \\
\cmidrule(lr){2-12}
& \cellcolor{tablegray}\textbf{Avg} & \textit{fr1\_desk} & \textit{fr1\_desk2} & \textit{fr1\_floor} & \textit{fr1\_room} & \textit{fr2\_desk} & \textit{fr2\_pio360} & \textit{fr2\_pioslam3} & \textit{fr3\_long\_off} & \textit{pioslam} & \textit{pioslam2} \\
\midrule
$\Delta$ & \cellcolor{tablegray}0.29 & 0.53 & 0.39 & 0.17 & 0.38 & 0.14 & 0.12 & 0.24 & 0.26 & 0.30 & 0.36 \\
$|\delta_{ij}|$ & \cellcolor{tablegray}-- & -- & -- & -- & -- & -- & -- & -- & -- & -- & -- \\
$n$, false & \cellcolor{tablegray}$\Sigma$\,0 & 0 & 0 & 0 & 0 & 0 & 0 & 0 & 0 & 0 & 0 \\
\bottomrule
\end{tabular*}
\\[4pt]
\begin{tabular*}{\textwidth}{@{\extracolsep{\fill}}lrrrrrrrrrrrr@{}}
\toprule
& \multicolumn{12}{c}{\textbf{EuRoC}} \\
\cmidrule(lr){2-13}
& \cellcolor{tablegray}\textbf{Avg} & \textit{MH\_01} & \textit{MH\_02} & \textit{MH\_03} & \textit{MH\_04} & \textit{MH\_05} & \textit{V1\_01} & \textit{V1\_02} & \textit{V1\_03} & \textit{V2\_01} & \textit{V2\_02} & \textit{V2\_03} \\
\midrule
$\Delta$ & \cellcolor{tablegray}0.34 & 0.29 & 0.43 & 0.44 & 0.37 & 0.32 & 0.37 & 0.23 & 0.37 & 0.37 & 0.24 & 0.25 \\
$|\delta_{ij}|$ & \cellcolor{tablegray}-- & -- & -- & -- & -- & -- & -- & -- & -- & -- & -- & -- \\
$n$, false & \cellcolor{tablegray}$\Sigma$\,0 & 0 & 0 & 0 & 0 & 0 & 0 & 0 & 0 & 0 & 0 & 0 \\
\bottomrule
\end{tabular*}
\\[4pt]
\begin{tabular*}{\textwidth}{@{\extracolsep{\fill}}lrrrrrrrrrrrrrr@{}}
\toprule
& \multicolumn{6}{c}{\textbf{ScaRF-ORI}} & \multicolumn{8}{c}{\textbf{Oxford Spires}} \\
\cmidrule(lr){2-7}\cmidrule(lr){8-15}
& \cellcolor{tablegray}\textbf{Avg} & \textit{ori\_r01} & \textit{ori\_r02} & \textit{ori\_r03} & \textit{ori\_r04} & \textit{ori\_r05} & \cellcolor{tablegray}\textbf{Avg} & \textit{bodl\_02} & \textit{chch\_02} & \textit{chch\_03} & \textit{keble\_02} & \textit{keble\_03} & \textit{obsv\_01} & \textit{obsv\_02} \\
\midrule
$\Delta$ & \cellcolor{tablegray}0.29 & 0.28 & 0.31 & 0.27 & 0.24 & 0.34 & \cellcolor{tablegray}0.49 & 0.45 & 0.45 & 0.56 & 0.77 & 0.58 & 0.34 & 0.30 \\
$|\delta_{ij}|$ & \cellcolor{tablegray}-- & -- & -- & -- & -- & -- & \cellcolor{tablegray}0.04 & 0.05 & 0.02 & -- & -- & -- & -- & -- \\
$n$, false & \cellcolor{tablegray}$\Sigma$\,0 & 0 & 0 & 0 & 0 & 0 & \cellcolor{tablegray}$\Sigma$\,33 & 8 & 18 & 0 & 0 & 2 & 3 & 2 \\
\bottomrule
\end{tabular*}
\\[4pt]
\begin{tabular*}{\textwidth}{@{\extracolsep{\fill}}lrrrrrrrrrrrr@{}}
\toprule
& \multicolumn{12}{c}{\textbf{KITTI}} \\
\cmidrule(lr){2-13}
& \cellcolor{tablegray}\textbf{Avg} & \textit{K00} & \textit{K01} & \textit{K02} & \textit{K03} & \textit{K04} & \textit{K05} & \textit{K06} & \textit{K07} & \textit{K08} & \textit{K09} & \textit{K10} \\
\midrule
$\Delta$ & \cellcolor{tablegray}0.21 & 0.14 & 0.84 & 0.10 & 0.13 & 0.08 & 0.11 & 0.13 & 0.17 & 0.20 & 0.19 & 0.22 \\
$|\delta_{ij}|$ & \cellcolor{tablegray}0.10 & 0.15 & -- & 0.09 & -- & -- & -- & -- & -- & 0.06 & 0.10 & -- \\
$n$, false & \cellcolor{tablegray}$\Sigma$\,136 & 14 & 2 & 38 & 5 & 0 & 1 & 0 & 0 & 48 & 22 & 6 \\
\bottomrule
\end{tabular*}
\\[5pt]
{\footnotesize $\Delta$: scene-scale variation \quad $|\delta_{ij}|$: loop-scale error of false candidates, drift removed \quad $n$, false: candidates over 30\,m apart}
\end{tabular}}
\caption{Scene-scale variation $\Delta$, the median loop-scale error $|\delta_{ij}|$ of unambiguously false candidates (drift removed; shown for sequences with at least five such candidates and a genuine anchor), and their count $n$, over 76 of the 77 sequences. The shaded Avg column gives the benchmark mean of $\Delta$ and of $|\delta_{ij}|$ and the sum (marked $\Sigma$) of the counts.}
\label{tab:venuespread}
\end{table*}

\begin{figure}[!tp]
\centering
\includegraphics[width=0.92\columnwidth]{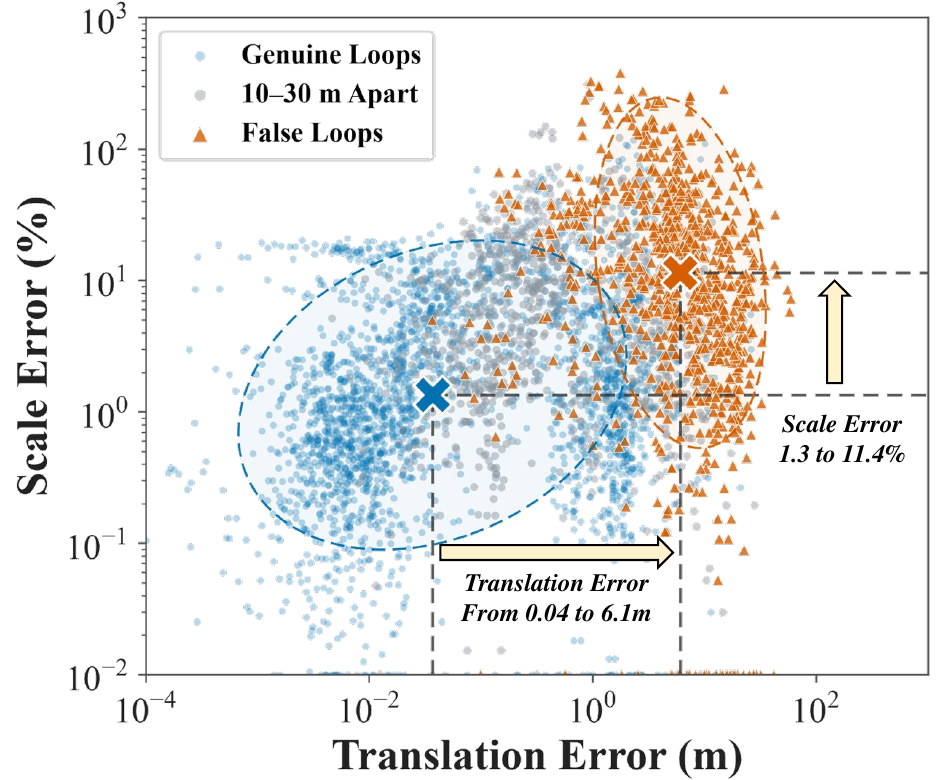}
\caption{False loop candidates corrupt pose, not scale, in every domain. Each point is a loop candidate from the three domains whose candidates reach beyond the 10\,m genuine cut (OpenLORIS, outdoor walking, driving); crosses mark medians, both axes log scaled. Pairs 10--30\,m apart (gray) enter no median. Conventions follow Figure~2 of the main paper.}
\label{fig:asymmetry_all}
\end{figure}

A loop candidate is genuine when the ground-truth distance between its two chunk windows is under 10\,m and unambiguously false when it exceeds 30\,m; pairs in between are ambiguous and enter no statistic. Every residual is measured against the chunk chain, as the estimator consumes it (Eq.~3), and ground truth enters only through these labels. To isolate $\delta_{ij}$, we group the candidates of a sequence into 30-chunk bands by the number of links they span and subtract the median signed misclosure of each band, the drift those candidates share.

The scene-scale variation $\Delta$ is the median log scale difference between two randomly chosen places of the same sequence (up to 400 chunk pairs). Table~\ref{tab:venuespread} reports it for 76 of the 77 sequences; office1-3 is near-stationary and excluded. $\Delta$ lies between 0.17 and 0.55 on the OpenLORIS indoor environments, between 0.30 and 0.77 on Oxford Spires, and between 0.08 and 0.22 on KITTI, except the loop-free highway KITTI-01 at 0.84. The median $|\delta_{ij}|$ of the false candidates lies below the $\Delta$ of its own sequence in 15 of the 16 measurable pairings; the exception, KITTI-00, sits at the boundary (0.15 against 0.14).

Figure~\ref{fig:asymmetry_all} pools every candidate of the three domains whose candidates reach beyond the 10\,m cut. From genuine loops to unambiguously false candidates the median translation error grows from 0.04 to 6.1\,m, while the median scale error moves from 1.3\% to 11.4\%. The pooled median exceeds the per-sequence values of Table~2 of the main paper (2.1--6.3\%) because the M2DGR street sequences enter here. The tails are heavier: over the 901 unambiguously false candidates, $|\delta_{ij}|$ has median 0.11, 95th percentile 0.82, 99th percentile 1.27, and maximum 1.58 in log scale, the largest values on the street sequences. Individual candidates therefore exceed $\Delta$, while the bound of Appendix~\ref{app:proof} needs only their means to stay within it; removing the candidates above the 95th percentile of their domain changes the scale-stage ATE by $+1.7\%$ on average over ten sequences.

\subsection{Symmetry of the Loop-Scale Error}
\label{app:symmetric}

\begin{figure}[!tp]
\centering
\includegraphics[width=0.9\columnwidth]{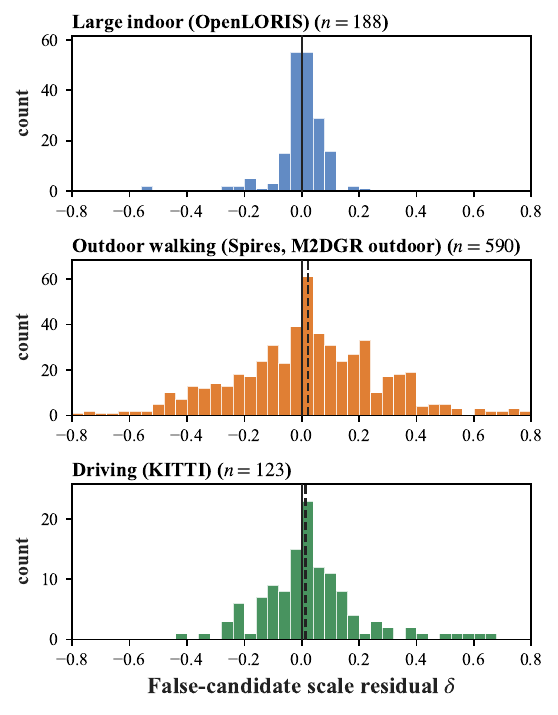}
\caption{The signed loop-scale error $\delta_{ij}$ of unambiguously false candidates (over 30\,m apart), drift removed (Eq.~3), pooled per domain; the solid line marks zero and the dashed line the median.}
\label{fig:symmetry}
\end{figure}

Figure~\ref{fig:symmetry} pools the signed $\delta_{ij}$ of the unambiguously false candidates per domain. The median is $+0.000$ on indoor environments (OpenLORIS, $n{=}188$), $+0.013$ on driving (KITTI, $n{=}123$), and $+0.022$ on outdoor walking (Oxford Spires and the M2DGR outdoor sequences, $n{=}590$), with negative/positive shares of 45/48, 41/54, and 42/56 percent. Outdoor walking shows a mild positive skew. Proposition~1 does not require exact symmetry: symmetric errors cancel, and the residual skew enters only through the bounded-bias term.

\section{Back-End Implementation and Diagnostics}
\label{app:algorithm}

\subsection{Cost}
The back-end is a one-shot CPU post-process: one closed-form solve over the links plus one pose graph over the chunks. Over all 77 sequences it takes 2.1\,s on the median sequence and under 6\,s on the heaviest (\textit{street\_01}, 826 loop candidates). The cost that grows with the loop candidates lies in the front end, which runs one joint re-inference per candidate. On seven sequences, one per benchmark, joint re-inference takes 20\% of the end-to-end time (11--28\%), the chunk forward passes 44\%, alignment 15\%, retrieval and I/O 20\%, and the back-end under 0.1\%; the pipeline runs at 3.3 frames per second (2.8--3.9), so it is an offline system. Peak GPU memory is 8.9\,GB on the 18{,}265-frame \textit{street\_02}.

Table~\ref{tab:runtime3sys} compares end-to-end wall-clock time. \method{} is slower than SwiftVGGT and DROID-SLAM on every sequence and, once its retrieval time is counted, slower than VGGT-Long on every sequence that VGGT-Long completes: \method{} runs one joint re-inference per loop candidate (168 on \textit{market1-1}), while VGGT-Long verifies its candidates down to a few loop edges first (8 on the same sequence) and SwiftVGGT runs none. On \textit{street\_02} only \method{} completes, in 64 minutes.

\begin{table}[t]
\centering
{\small\setlength{\tabcolsep}{4pt}
\begin{tabular}{@{}lrrrrr@{}}
\toprule
 & corr1-5 & fr3\_office & KITTI-05 & mkt1-1 & street\_02 \\
\midrule
Frames & 4{,}377 & 2{,}582 & 2{,}761 & 6{,}143 & 18{,}265 \\
Candidates & 115 & 71 & 32 & 168 & 256 \\
\midrule
DROID & 146$^{\ddagger}$ & 64 & 191$^{\ddagger}$ & 169 & F \\
VGGT-L & 863 & 676 & 322 & 1{,}223 & F \\
Swift & 409 & 340 & 145 & 565 & F \\
LoGeR & F$^{\dagger}$ & 327 & 388 & F$^{\dagger}$ & F$^{\dagger}$ \\
\rowcolor{oursgreen}\textbf{\method{}}$^{\mathsection}$ & 1{,}159 & 661 & 551 & 1{,}615 & 3{,}839 \\
\bottomrule
\end{tabular}}
\caption{End-to-end wall-clock seconds, one system at a time on the evaluation machine (corr = corridor, mkt = market, fr3\_office = fr3\_long\_office). Candidates: loop candidates of \method{}. F: fails to complete. $^{\dagger}$Exceeds the 64\,GB host memory. $^{\ddagger}$Nondeterministic back-end; the wall clock is stable across runs. $^{\mathsection}$Excludes loop-candidate retrieval, about 20\% of the end-to-end time.}
\label{tab:runtime3sys}
\end{table}

\paragraph{Alignment Variant.}
Our implementation runs the robust Sim(3) fit of Section~4 of the main paper in a voxelized form: rotation and translation on Cauchy-reweighted voxel centroids with an anisotropic ray reweighting, and scale from the raw-point robust fit. On five sequences the two forms agree to within 0.3\% in mean chain ATE; on corridor1-5 the voxelized form reaches 1.92\,m where the plain fit reaches 2.50\,m.

\subsection{Pose-Stage Diagnostics}
\label{app:threshold}
The two constants are not sensitive: over $\kappa \in [2,4]$ and $\tau_{\mathrm{div}} \in [0.10,0.20]$ the 77-sequence mean ATE changes by $-1.3\%$ to $+2.0\%$. The largest accepted $\mathrm{div}$ is 0.144, and rejections begin at 0.151.

\subsection{Failure Cases}
\label{app:failures}
On six of the 77 sequences the full back-end ends with higher ATE than the native chunk chain (Table~\ref{tab:failures}); the largest degradation is 1.16\,m (gate\_02).

\begin{table}[t]
\centering
{\small
\begin{tabular}{@{}lrrrl@{}}
\toprule
Sequence & native & scale stage & full & origin \\
\midrule
tum fr1\_room & 0.16 & 0.13 & 0.35 & pose \\
tum fr1\_floor & 0.10 & 0.10 & 0.12 & pose \\
home1-2 & 0.85 & 0.65 & 1.66 & pose \\
m2dgr gate\_02 & 10.94 & 5.28 & 12.10 & pose \\
m2dgr door\_01 & 1.72 & 2.76 & 2.55 & scale \\
corridor1-2 & 3.09 & 3.28 & 3.28 & scale \\
\bottomrule
\end{tabular}}
\caption{The six sequences where the back-end degrades the native chain (ATE, m). ``Scale stage'' = after the scale stage only.}
\label{tab:failures}
\end{table}

Four failures originate in the pose stage. The pose graph can degrade the trajectory \emph{between} chunk positions while moving the chunk positions themselves little, and the divergence check (Eq.~8) measures only that displacement, so such a solution passes; we call this the displacement-not-accuracy limitation. No choice of $\tau_{\mathrm{div}}$ rejects the four: their $\mathrm{div}$ values, 0.028--0.144, lie inside the range of the correctly accepted solutions. Two failures originate in the scale stage: on door\_01 and corridor1-2 the chunk chain has little scale drift, so the misclosures contain mostly the loop-scale error, and the correction, proportional to the misclosure, spreads that error over the links.

\section{Additional Ablations}
\label{app:additional}

\subsection{Robust Estimators for the Scale Stage}
\label{app:robustscale}

Table~\ref{tab:robustscale} replays the misclosure sets of all 77 sequences through four robust alternatives to the uniform solve of Eq.~4: Huber IRLS, graduated non-convexity with the Geman--McClure kernel (GNC), switchable constraints, and a RANSAC consensus fit. All five estimators keep the chain prior at unit weight and reweight only the loop-candidate equations. No estimator dominates. Huber is better than uniform weighting on 35 sequences and worse on 35, and its lower M2DGR mean comes from a single sequence (street\_02, 20.7 against 32.3\,m). GNC and switchable constraints are worse on 46 of the 77 sequences and fail where drift is largest (street\_02: 103.3 and 125.4\,m against 32.3\,m), because down-weighting large residuals discards the far loop candidates that measure the drift. The reverse case exists: on KITTI-00 every robust variant beats uniform weighting (17.0 to 20.3 against 26.2\,m).

\begin{table}[t]
\centering
\small
\setlength{\tabcolsep}{4pt}
\begin{tabular}{lrrrrr}
\toprule
Benchmark & Uniform & Huber & GNC & SC & RANSAC \\
\midrule
OpenLORIS & 1.45 & 1.44 & \textbf{1.43} & \textbf{1.43} & 1.44 \\
ScaRF-ORI & \textbf{0.71} & 0.72 & 0.72 & 0.72 & 0.72 \\
EuRoC & \textbf{1.94} & \textbf{1.94} & 1.97 & 1.97 & \textbf{1.94} \\
TUM & 0.21 & \textbf{0.20} & \textbf{0.20} & 0.21 & \textbf{0.20} \\
KITTI & 27.5 & \textbf{27.0} & 33.9 & 29.3 & 28.5 \\
M2DGR & 5.17 & \textbf{4.05} & 11.5 & 13.5 & 7.36 \\
Oxford Spires & \textbf{5.65} & 5.74 & 5.93 & 5.91 & 5.77 \\
\bottomrule
\end{tabular}
\caption{Robust alternatives for the scale stage: mean scale-stage ATE (m) per benchmark on the same misclosure sets, 77 sequences. SC $=$ switchable constraints. The uniform column is the estimator \method{} uses (Eq.~4).}
\label{tab:robustscale}
\end{table}

\subsection{Loop Verification over the Contaminated Benchmarks}
\label{app:verif29}

The main paper compares the scale stage on all retrieval candidates and on the candidates that pass the SIFT epipolar check; the verified setting is the production pipeline. Over all 22 OpenLORIS and all 7 Oxford Spires sequences, verification discards a median 68\% of the loop candidates, degrades the result beyond 2\% on 11 sequences, stays within 2\% on 10, and improves it on 8. The largest degradations fall on the wide-baseline outdoor environments, where the epipolar check discards genuine far candidates ($+42\%$ on \textit{bodleian\_02}, $+45\%$ on \textit{observatory\_02}).

\subsection{Retrieval Descriptor}
\label{app:retrieval}
Table~\ref{tab:retrieval3way} compares the 128-D voxel descriptor of Section~4 of the main paper with SALAD and with SwiftVGGT's internal descriptor, on the 72 sequences with enough ground-truth revisits to score retrieval.

\begin{table}[t]
\centering
{\small\setlength{\tabcolsep}{4pt}
\begin{tabular}{@{}lrrr@{}}
\toprule
Benchmark & Ours (128-D) & SALAD (8448-D) & Swift (512-D) \\
\midrule
OpenLORIS & 0.818 & \textbf{0.862} & 0.821 \\
EuRoC & 0.918 & 0.932 & \textbf{0.939} \\
TUM & 0.923 & \textbf{0.944} & 0.935 \\
KITTI & \textbf{0.849} & 0.840 & 0.828 \\
M2DGR & 0.787 & \textbf{0.819} & 0.779 \\
ScaRF-ORI & 0.842 & \textbf{0.852} & 0.837 \\
Oxford Spires & 0.515 & \textbf{0.628} & 0.504 \\
\bottomrule
\end{tabular}}
\caption{Retrieval R@5 per benchmark: our 128-D voxel descriptor, SALAD, and SwiftVGGT's internal descriptor (KITTI counts the six sequences with loops).}
\label{tab:retrieval3way}
\end{table}

\section{Full Per-Sequence Results and Trajectory Visualizations}
\label{app:fulltable}

Table~\ref{tab:perseq_extra} adds the native chain and the scale stage alone to the per-sequence results of Tables~3 and 4 of the main paper.

\begin{table*}[!tp]
\centering
{\small\setlength{\tabcolsep}{2.5pt}\renewcommand{\arraystretch}{1.05}
\begin{tabular}{@{}c@{}}
{\setlength{\tabcolsep}{3.94pt}%
\begin{tabular}{@{}l*{13}{r}@{}}
\toprule
& \multicolumn{13}{c}{\textbf{OpenLORIS} (1 of 2)} \\
\cmidrule(lr){2-14}
& \cellcolor{tablegray}\textbf{Avg*} & \cellcolor{tablegray}\textbf{Avg} & \textit{cafe1-1} & \textit{cafe1-2} & \textit{corr1-1} & \textit{corr1-2} & \textit{corr1-3} & \textit{corr1-4} & \textit{corr1-5} & \textit{home1-1} & \textit{home1-2} & \textit{home1-3} & \textit{home1-4} \\
\midrule
Native chain & \cellcolor{tablegray}1.34 & \cellcolor{tablegray}2.04 & 0.63 & 0.57 & \textbf{12.4} & \textbf{3.09} & \textbf{1.79} & 0.75 & 6.08 & \textbf{0.90} & 0.85 & 0.70 & 0.42 \\
Scale only & \cellcolor{tablegray}\textbf{0.80} & \cellcolor{tablegray}\textbf{1.45} & 0.36 & \textbf{0.43} & 12.8 & 3.28 & 1.85 & \textbf{0.63} & \textbf{1.92} & 0.95 & \textbf{0.65} & \textbf{0.44} & \textbf{0.30} \\
\rowcolor{oursgreen}\multicolumn{1}{@{}>{\columncolor{oursgreen}[0pt][\tabcolsep]}l}{\textbf{\method{} (full)}} & 0.83 & 1.46 & \textbf{0.30} & \textbf{0.43} & 12.8 & 3.28 & 1.85 & \textbf{0.63} & \textbf{1.92} & 0.93 & 1.66 & \textbf{0.44} & \multicolumn{1}{>{\columncolor{oursgreen}[\tabcolsep][0pt]}r@{}}{\textbf{0.30}} \\
\bottomrule
\end{tabular}}
\\[4pt]
{\setlength{\tabcolsep}{6.28pt}%
\begin{tabular}{@{}l*{13}{r}@{}}
\toprule
& \multicolumn{13}{c}{\textbf{OpenLORIS} (2 of 2)} \\
\cmidrule(lr){2-14}
& \cellcolor{tablegray}\textbf{Avg*} & \cellcolor{tablegray}\textbf{Avg} & \textit{home1-5} & \textit{mkt1-1} & \textit{mkt1-2} & \textit{mkt1-3} & \textit{off1-1} & \textit{off1-2} & \textit{off1-3} & \textit{off1-4} & \textit{off1-5} & \textit{off1-6} & \textit{off1-7} \\
\midrule
Native chain & \cellcolor{tablegray}1.34 & \cellcolor{tablegray}2.04 & 0.27 & 6.65 & 2.98 & 5.76 & 0.13 & \textbf{0.12} & \textbf{0.03} & 0.28 & 0.23 & 0.18 & 0.10 \\
Scale only & \cellcolor{tablegray}\textbf{0.80} & \cellcolor{tablegray}\textbf{1.45} & \textbf{0.25} & 1.55 & \textbf{2.46} & 2.99 & \textbf{0.11} & \textbf{0.12} & \textbf{0.03} & 0.30 & \textbf{0.13} & \textbf{0.15} & \textbf{0.09} \\
\rowcolor{oursgreen}\multicolumn{1}{@{}>{\columncolor{oursgreen}[0pt][\tabcolsep]}l}{\textbf{\method{} (full)}} & 0.83 & 1.46 & \textbf{0.25} & \textbf{1.32} & \textbf{2.46} & \textbf{2.61} & \textbf{0.11} & \textbf{0.12} & \textbf{0.03} & \textbf{0.23} & 0.16 & \textbf{0.15} & \multicolumn{1}{>{\columncolor{oursgreen}[\tabcolsep][0pt]}r@{}}{\textbf{0.09}} \\
\bottomrule
\end{tabular}}
\\[4pt]
{\setlength{\tabcolsep}{4.55pt}%
\begin{tabular}{@{}l*{12}{r}@{}}
\toprule
& \multicolumn{12}{c}{\textbf{M2DGR}} \\
\cmidrule(lr){2-13}
& \cellcolor{tablegray}\textbf{Avg} & \textit{door\_01} & \textit{gate\_01} & \textit{gate\_02} & \textit{gate\_03} & \textit{hall\_01} & \textit{hall\_02} & \textit{hall\_03} & \textit{room\_01} & \textit{room\_02} & \textit{street\_01} & \textit{street\_02} \\
\midrule
Native chain & \cellcolor{tablegray}29.2 & \textbf{1.72} & 3.69 & 10.9 & 5.88 & 1.85 & 1.31 & 1.33 & \textbf{0.67} & 0.28 & 128 & 165 \\
Scale only & \cellcolor{tablegray}\textbf{5.17} & 2.76 & 3.35 & \textbf{5.28} & \textbf{1.74} & 2.00 & 1.23 & 1.02 & \textbf{0.67} & 0.28 & \textbf{6.23} & 32.3 \\
\rowcolor{oursgreen}\multicolumn{1}{@{}>{\columncolor{oursgreen}[0pt][\tabcolsep]}l}{\textbf{\method{} (full)}} & 5.31 & 2.55 & \textbf{2.44} & 12.1 & 2.13 & \textbf{0.55} & \textbf{0.40} & \textbf{0.31} & \textbf{0.67} & \textbf{0.21} & 7.06 & \multicolumn{1}{>{\columncolor{oursgreen}[\tabcolsep][0pt]}r@{}}{\textbf{29.9}} \\
\bottomrule
\end{tabular}}
\\[4pt]
{\setlength{\tabcolsep}{3.59pt}%
\begin{tabular}{@{}l*{11}{r}@{}}
\toprule
& \multicolumn{11}{c}{\textbf{TUM RGB-D}} \\
\cmidrule(lr){2-12}
& \cellcolor{tablegray}\textbf{Avg} & \textit{fr1\_desk} & \textit{fr1\_desk2} & \textit{fr1\_floor} & \textit{fr1\_room} & \textit{fr2\_desk} & \textit{fr2\_pio360} & \textit{fr2\_pioslam3} & \textit{fr3\_long\_off} & \textit{pioslam} & \textit{pioslam2} \\
\midrule
Native chain & \cellcolor{tablegray}0.25 & 0.05 & 0.05 & \textbf{0.10} & 0.16 & 0.13 & 0.24 & 0.36 & 0.13 & 0.46 & 0.83 \\
Scale only & \cellcolor{tablegray}0.21 & 0.04 & 0.04 & \textbf{0.10} & \textbf{0.13} & \textbf{0.12} & 0.22 & 0.28 & 0.09 & 0.34 & 0.73 \\
\rowcolor{oursgreen}\multicolumn{1}{@{}>{\columncolor{oursgreen}[0pt][\tabcolsep]}l}{\textbf{\method{} (full)}} & \textbf{0.18} & \textbf{0.03} & \textbf{0.03} & 0.12 & 0.35 & \textbf{0.12} & \textbf{0.15} & \textbf{0.19} & \textbf{0.07} & \textbf{0.26} & \multicolumn{1}{>{\columncolor{oursgreen}[\tabcolsep][0pt]}r@{}}{\textbf{0.47}} \\
\bottomrule
\end{tabular}}
\\[4pt]
{\setlength{\tabcolsep}{6.66pt}%
\begin{tabular}{@{}l*{12}{r}@{}}
\toprule
& \multicolumn{12}{c}{\textbf{EuRoC}} \\
\cmidrule(lr){2-13}
& \cellcolor{tablegray}\textbf{Avg} & \textit{MH\_01} & \textit{MH\_02} & \textit{MH\_03} & \textit{MH\_04} & \textit{MH\_05} & \textit{V1\_01} & \textit{V1\_02} & \textit{V1\_03} & \textit{V2\_01} & \textit{V2\_02} & \textit{V2\_03} \\
\midrule
Native chain & \cellcolor{tablegray}2.23 & 1.76 & 2.09 & 2.79 & 4.53 & 4.43 & 1.50 & \textbf{1.72} & 1.31 & 1.30 & 1.33 & 1.78 \\
Scale only & \cellcolor{tablegray}1.94 & \textbf{1.58} & 1.53 & 2.84 & 3.70 & \textbf{3.68} & 1.28 & 1.76 & \textbf{1.29} & 0.99 & \textbf{1.04} & \textbf{1.62} \\
\rowcolor{oursgreen}\multicolumn{1}{@{}>{\columncolor{oursgreen}[0pt][\tabcolsep]}l}{\textbf{\method{} (full)}} & \textbf{1.50} & 1.60 & \textbf{1.25} & \textbf{1.14} & \textbf{1.57} & \textbf{3.68} & \textbf{0.79} & 1.76 & \textbf{1.29} & \textbf{0.74} & \textbf{1.04} & \multicolumn{1}{>{\columncolor{oursgreen}[\tabcolsep][0pt]}r@{}}{\textbf{1.62}} \\
\bottomrule
\end{tabular}}
\\[4pt]
{\setlength{\tabcolsep}{25.10pt}%
\begin{tabular}{@{}l*{6}{r}@{}}
\toprule
& \multicolumn{6}{c}{\textbf{ScaRF-ORI}} \\
\cmidrule(lr){2-7}
& \cellcolor{tablegray}\textbf{Avg}& \textit{ori\_r01}& \textit{ori\_r02}& \textit{ori\_r03}& \textit{ori\_r04}& \textit{ori\_r05} \\
\midrule
Native chain & \cellcolor{tablegray}0.77& 0.87& 0.85& 0.69& 0.76& 0.68 \\
Scale only & \cellcolor{tablegray}0.71& 0.88& 0.78& 0.57& 0.66& 0.67 \\
\rowcolor{oursgreen}\multicolumn{1}{@{}>{\columncolor{oursgreen}[0pt][\tabcolsep]}l}{\textbf{\method{} (full)}} & \textbf{0.30} & \textbf{0.65} & \textbf{0.23} & \textbf{0.18} & \textbf{0.24} & \multicolumn{1}{>{\columncolor{oursgreen}[\tabcolsep][0pt]}r@{}}{\textbf{0.19}} \\
\bottomrule
\end{tabular}}
\\[4pt]
{\setlength{\tabcolsep}{14.02pt}%
\begin{tabular}{@{}l*{8}{r}@{}}
\toprule
& \multicolumn{8}{c}{\textbf{Oxford Spires}} \\
\cmidrule(lr){2-9}
& \cellcolor{tablegray}\textbf{Avg}& \textit{bodl\_02}& \textit{chch\_02}& \textit{chch\_03}& \textit{keble\_02}& \textit{keble\_03}& \textit{obsv\_01}& \textit{obsv\_02} \\
\midrule
Native chain & \cellcolor{tablegray}8.66& 17.2& 12.4& 4.98& 6.04& 5.94& 6.61& 7.53 \\
Scale only & \cellcolor{tablegray}5.65& 12.2& 6.34& 2.47& 2.32& 3.51& 6.15& 6.61 \\
\rowcolor{oursgreen}\multicolumn{1}{@{}>{\columncolor{oursgreen}[0pt][\tabcolsep]}l}{\textbf{\method{} (full)}} & \textbf{3.84} & \textbf{11.2} & \textbf{6.06} & \textbf{1.27} & \textbf{2.15} & \textbf{2.48} & \textbf{1.61} & \multicolumn{1}{>{\columncolor{oursgreen}[\tabcolsep][0pt]}r@{}}{\textbf{2.10}} \\
\bottomrule
\end{tabular}}
\\[4pt]
{\setlength{\tabcolsep}{9.49pt}%
\begin{tabular}{@{}l*{13}{r}@{}}
\toprule
& \multicolumn{13}{c}{\textbf{KITTI}} \\
\cmidrule(lr){2-14}
& \cellcolor{tablegray}\textbf{Avg*} & \cellcolor{tablegray}\textbf{Avg} & \textit{K00} & \textit{K01} & \textit{K02} & \textit{K03} & \textit{K04} & \textit{K05} & \textit{K06} & \textit{K07} & \textit{K08} & \textit{K09} & \textit{K10} \\
\midrule
Native chain & \cellcolor{tablegray}24.4 & \cellcolor{tablegray}39.7 & 27.1 & 192 & 65.3 & 8.75 & \textbf{2.90} & 18.9 & 10.5 & 8.71 & 34.8 & 51.1 & 16.3 \\
Scale only & \cellcolor{tablegray}15.9 & \cellcolor{tablegray}27.5 & 26.2 & \textbf{144} & \textbf{43.0} & \textbf{2.60} & \textbf{2.90} & 13.2 & 9.13 & 7.78 & \textbf{20.6} & \textbf{24.5} & \textbf{8.79} \\
\rowcolor{oursgreen}\multicolumn{1}{@{}>{\columncolor{oursgreen}[0pt][\tabcolsep]}l}{\textbf{\method{} (full)}} & \textbf{13.3} & \textbf{25.2} & \textbf{13.2} & \textbf{144} & \textbf{43.0} & \textbf{2.60} & \textbf{2.90} & \textbf{7.30} & \textbf{4.27} & \textbf{5.40} & \textbf{20.6} & \textbf{24.5} & \multicolumn{1}{>{\columncolor{oursgreen}[\tabcolsep][0pt]}r@{}}{\textbf{8.79}} \\
\bottomrule
\end{tabular}}
\end{tabular}}
\caption{Per-sequence ATE RMSE (m) for the native chain, the scale stage alone, and the full back-end of \method{} (the values reported in the main paper). ``Scale only'' disables the pose stage; the native chain is our front end without the back-end. Bold marks the lowest of the three rows per sequence; shaded columns are benchmark means (Avg* as in the main tables).}
\label{tab:perseq_extra}
\end{table*}

\subsection{Trajectory Visualizations}
\label{app:trajviz}

\begin{figure*}[t]
\centering
\includegraphics[width=\textwidth]{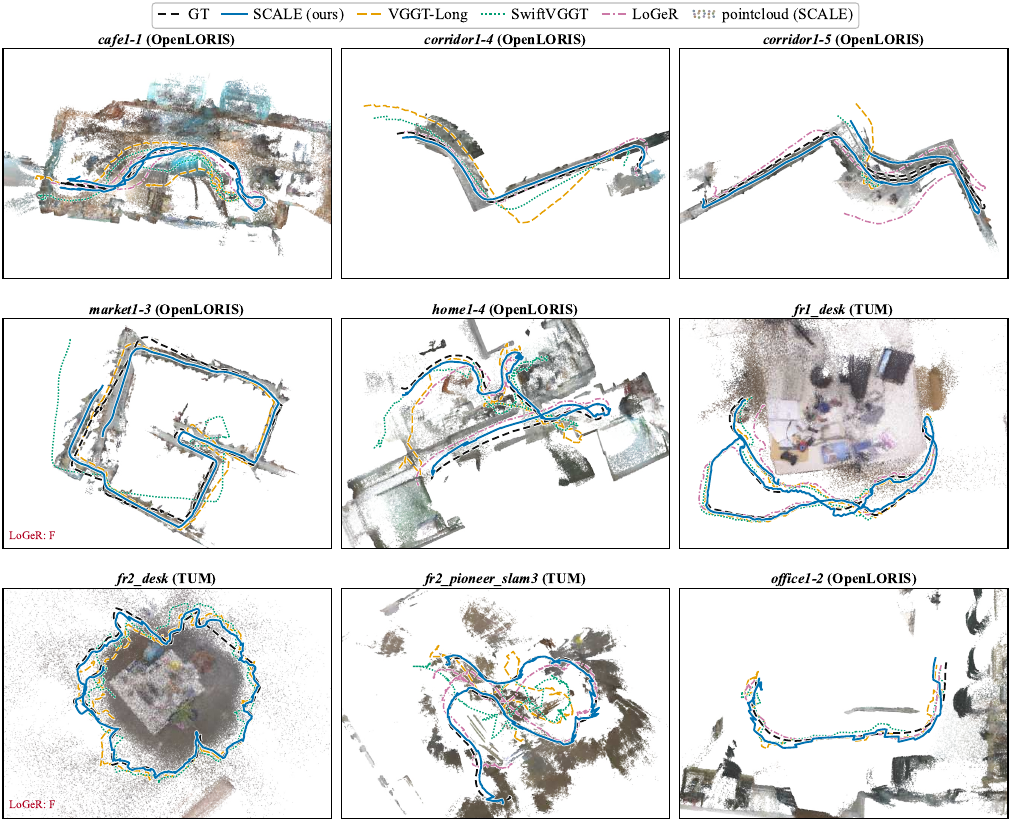}
\caption{Trajectories over the \method{} point-cloud reconstruction, part 1 of 3: small-scale indoor (OpenLORIS, TUM RGB-D). GT is the black dashed line; \method{} is the solid blue line.}
\label{fig:mapgallery}
\end{figure*}

\begin{figure*}[t]
\centering
\includegraphics[width=\textwidth]{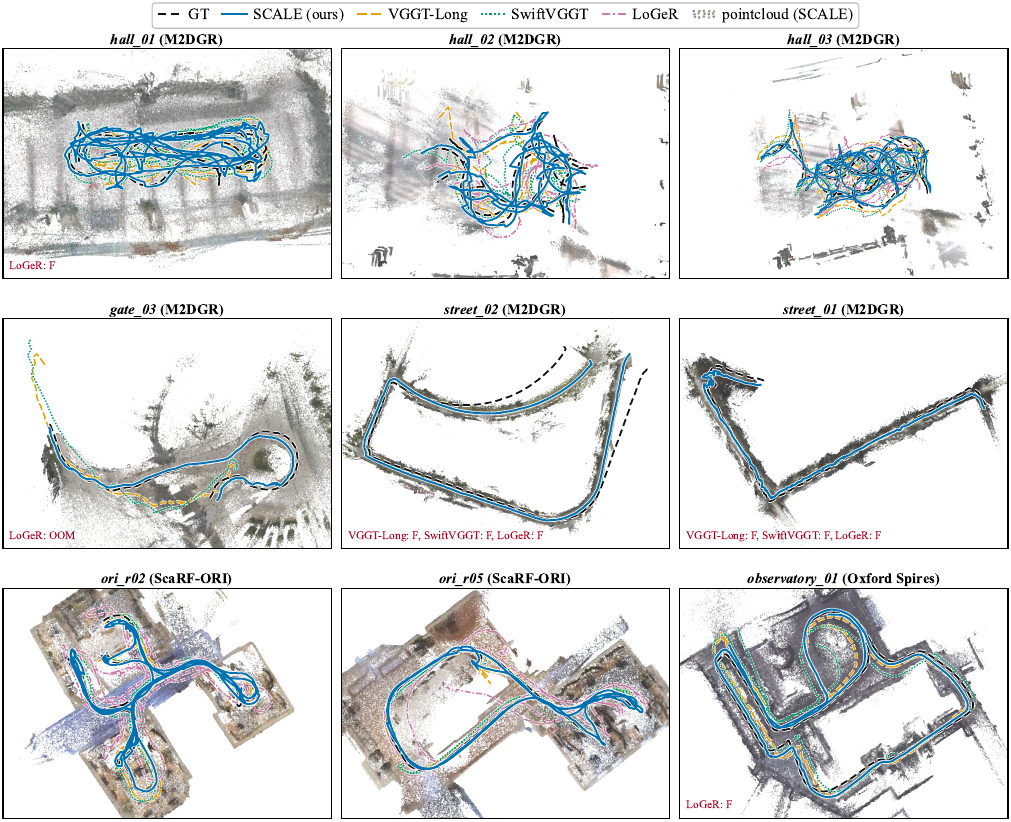}
\caption{Trajectories over the \method{} point-cloud reconstruction, part 2 of 3: M2DGR, ScaRF-ORI, and Oxford Spires. LoGeR runs out of memory on \textit{gate\_03}, and three systems fail on the two street sequences (\textit{street\_01}, 15k frames; \textit{street\_02}, 18k frames).}
\label{fig:mapgallery_b}
\end{figure*}

\begin{figure*}[t]
\centering
\includegraphics[width=\textwidth]{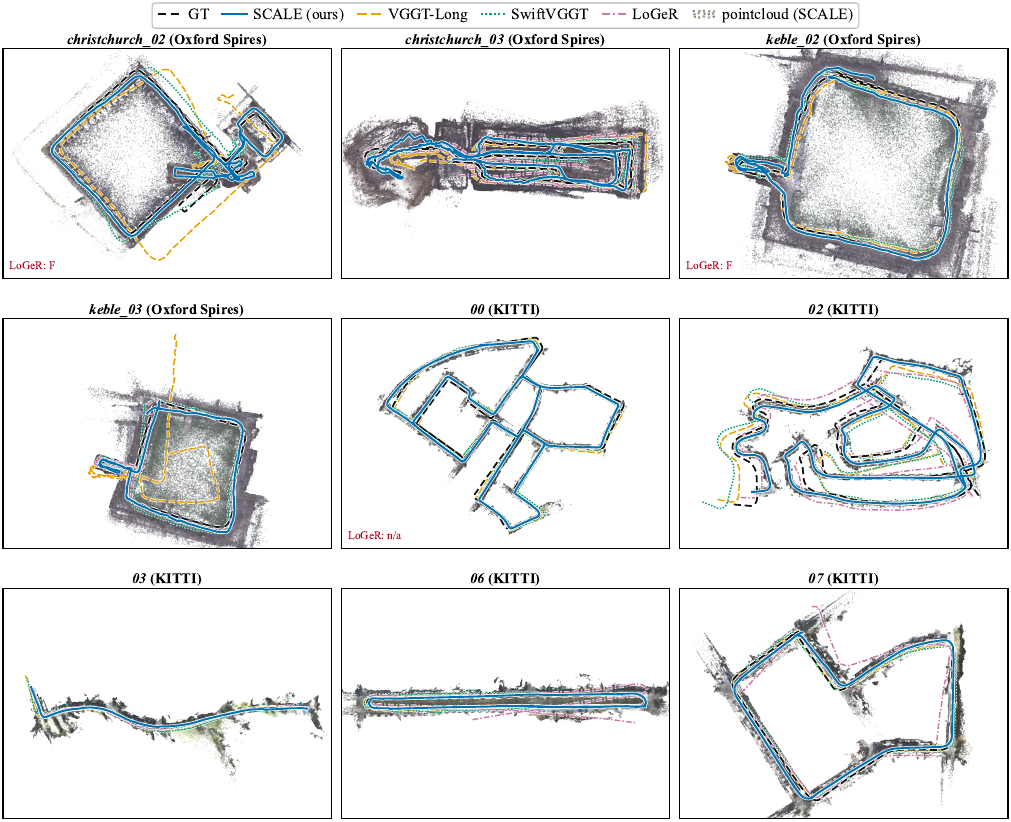}
\caption{Trajectories over the \method{} point-cloud reconstruction, part 3 of 3: Oxford Spires and KITTI. The LoGeR result on KITTI-00 is cited from its publication, so no trajectory is available (n/a).}
\label{fig:mapgallery_c}
\end{figure*}

Figures~\ref{fig:mapgallery}--\ref{fig:mapgallery_c} compare the trajectories of \method{}, VGGT-Long, SwiftVGGT, and LoGeR against ground truth over the \method{} point cloud for twenty-seven sequences, each trajectory aligned to ground truth with one similarity transform (Umeyama). A missing curve marks a failure (F in Tables~3 and 4 of the main paper) or the cited LoGeR result on KITTI-00.

\end{document}